%% file: iclr2027_conference.tex
\documentclass{article} % For LaTeX2e
\usepackage{iclr2027_conference,times}

\input{math_commands.tex}

\usepackage{hyperref}
\usepackage{url}

\usepackage{graphicx}
\usepackage{subcaption}
\usepackage{adjustbox}
\usepackage{booktabs}
\usepackage{multirow}
\usepackage{algorithm}
\usepackage{algpseudocode}

\usepackage{wrapfig}

\title{Intermediate-Goal-Informed Scorer for \\
Long-Horizon Goal-Conditioned RL}

\author{
{\bfseries
Jinwoo Choi\textsuperscript{\normalfont 1} \quad
Jung-Taak Kim\textsuperscript{\normalfont 1} \quad
Sang-Hyun Lee\textsuperscript{\normalfont 2*} \quad
Seung-Woo Seo\textsuperscript{\normalfont 1*}
} \\[4pt]
{\normalfont
\textsuperscript{1}Seoul National University \quad
\textsuperscript{2}Ajou University
}
}

\iclrfinalcopy % Uncomment for camera-ready version, but NOT for submission.
\begin{document}

\maketitle

\begingroup
\renewcommand{\thefootnote}{\fnsymbol{footnote}}
\footnotetext[1]{Equal advising.}
\endgroup

\begin{abstract}
Long-horizon goal-conditioned reinforcement learning faces a central challenge in reliably distinguishing which primitive actions are useful for distant goals. As the goal becomes more distant, action-dependent differences can become weak relative to estimation noise, making primitive-action discrimination increasingly difficult. Prior work has addressed this challenge through hierarchical methods using intermediate goals and flat methods learning long-horizon values or goal-reaching relations. However, hierarchical methods introduce additional complexity, while accurate long-horizon estimation in flat methods does not necessarily ensure effective primitive-action discrimination. To address this challenge, we propose the Intermediate-Goal-Informed Scorer (IGIS), which learns a more discriminative representation for primitive-action scoring. IGIS constructs a goal-conditioned action scorer from state-action and state-goal representations and strengthens the distant-goal representation by distilling shorter-horizon information from intermediate-goal representations along offline trajectories. This enables more effective discrimination among candidate actions while requiring neither subgoal generation nor hierarchical execution at test time. Across challenging long-horizon locomotion and manipulation benchmarks, IGIS shows consistent gains over strong baselines.
\end{abstract}

\input{text/01_introduction}

\input{text/02_related_work}

\input{text/03_Preliminaries}

\input{text/04_methods}

\input{text/05_experiments}

\input{text/06_conclusion}

\newpage

\bibliography{iclr2027_conference}
\bibliographystyle{iclr2027_conference}

\newpage
\appendix

\input{text/appendix/interpretation}

\input{text/appendix/policy_extraction_details}

\input{text/appendix/algorithm}

\input{text/appendix/hyperparameters}

\input{text/appendix/additional_experimental_details}

\input{text/appendix/additional_experiments}

\input{text/appendix/limitations}

\end{document}

%% file: math_commands.tex
\usepackage{amsmath,amsfonts,bm}

\def\eqref#1{equation~\ref{#1}}
\def\1{\bm{1}}

\DeclareMathAlphabet{\mathsfit}{\encodingdefault}{\sfdefault}{m}{sl}
\SetMathAlphabet{\mathsfit}{bold}{\encodingdefault}{\sfdefault}{bx}{n}

\DeclareMathOperator*{\argmax}{arg\,max}

%% file: text/01_introduction.tex
\section{Introduction}

Offline goal-conditioned reinforcement learning (GCRL) aims to learn goal-conditioned behaviors that can reach diverse goals from a given current state using only pre-collected offline trajectories \citep{chebotar2021actionable, yang2022rethinking}. A central difficulty in this setting is learning effective behavior toward distant goals. For nearby goals, differences among candidate actions can provide a relatively clear signal about which actions are more useful for goal reaching. As the goal becomes more distant, however, these action-dependent differences can become weak relative to estimation noise, resulting in a low signal-to-noise ratio for distinguishing primitive actions \citep{park2023hiql}. Consequently, a key challenge in long-horizon GCRL is to reliably discriminate which primitive actions are more useful for reaching distant goals.

To address this challenge, prior work on long-horizon GCRL has broadly followed two directions: hierarchical approaches and flat long-horizon approaches. Hierarchical approaches decompose a long goal-reaching task into a sequence of shorter-horizon subgoal-conditioned problems \citep{park2023hiql}. A high-level policy selects intermediate goals, while a low-level policy executes primitive actions to reach them. In contrast, flat long-horizon approaches directly handle distant goals without an explicit hierarchy, focusing on learning more accurate long-horizon goal-conditioned values, temporal distances, or other goal-reaching relations \citep{liu2023metric, wang2023optimal}. However, both directions have their own limitations. Hierarchical approaches require additional architectural and inference complexity through high-level policies, subgoal generation, and hierarchical execution. Flat approaches, meanwhile, still face the challenge that accurately estimating long-horizon values or distances does not necessarily yield a sufficiently discriminative signal among primitive actions. For distant goals, action-dependent differences in these estimates can remain small relative to estimation noise, making it difficult to reliably determine which primitive action is more useful at the current state. This raises a natural question: \textit{can intermediate-goal information improve primitive-action discrimination for distant goals without generating or executing subgoals at test time?}

\input{figures_tables/fig_table_text/fig_intro}

Motivated by this perspective, we introduce the \textbf{Intermediate-Goal-Informed Scorer (IGIS)} for long-horizon offline GCRL. Rather than improving long-horizon Q-value accuracy, IGIS focuses on learning a more discriminative representation for primitive-action scoring. IGIS constructs a goal-conditioned action scorer by combining a state-action representation with a state-goal representation. For distant goals, however, the state-goal representation itself may provide only a weak signal for distinguishing among primitive actions. Our key idea is to strengthen this representation by distilling shorter-horizon information from intermediate-goal representations along offline trajectories. The resulting state-goal representation allows the scorer to more effectively distinguish which candidate actions are more useful for reaching the distant goal. The learned scorer can serve as a training signal for actor learning or be used to rank candidate actions, while requiring neither subgoal generation nor hierarchical execution at test time.

Our contributions are summarized as follows. First, we introduce a learning principle that leverages intermediate goals as sources of shorter-horizon information for improving primitive-action discrimination, rather than as subgoals to be generated and executed at test time. Second, we instantiate this principle with the Intermediate-Goal-Informed Scorer (IGIS), which distills intermediate-goal information into the state-goal representation used for primitive-action scoring while retaining flat action selection at test time. Third, we evaluate IGIS on challenging long-horizon locomotion and manipulation benchmarks and observe consistent gains over strong offline GCRL baselines.

%% file: figures_tables/fig_table_text/fig_intro.tex
\begin{figure*}[t]
    \centering
    \includegraphics[width=0.98\textwidth]{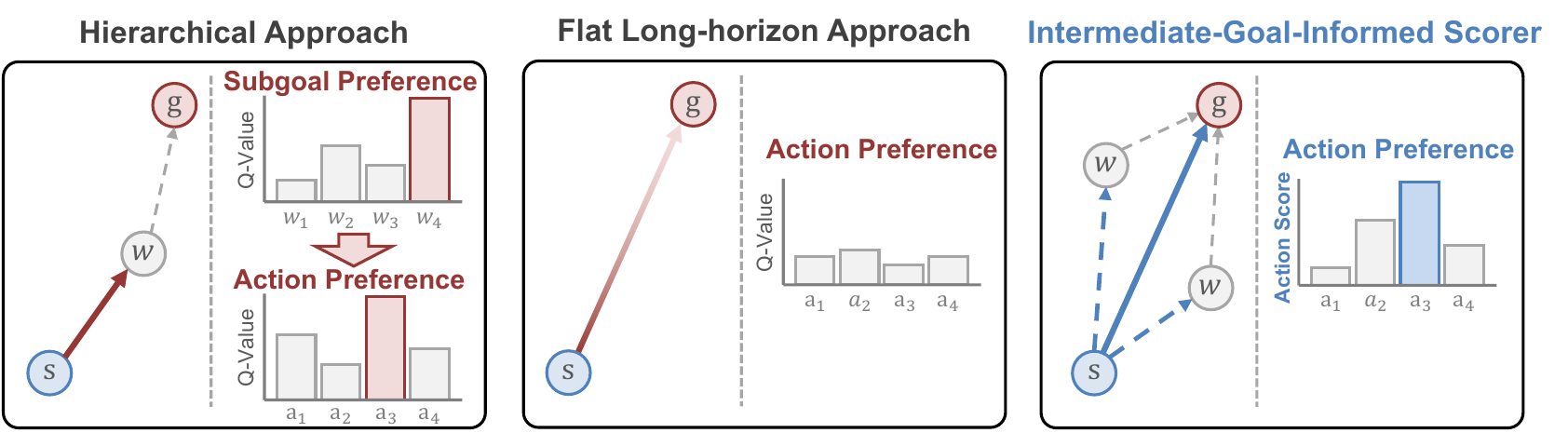}
    \caption{
        \textbf{Intermediate-goal-informed action scorer (IGIS).} Hierarchical methods use two-stage subgoal selection and action scoring, at the cost of additional architectural and inference complexity. Flat long-horizon methods directly score actions for the distant goal, but may still provide weak primitive-action discrimination. IGIS instead uses intermediate-goal information to learn a more discriminative final-goal action scorer, without using subgoals at test time.
    }
    \label{fig:intro}
    % \vspace{-10pt}
\end{figure*}

%% file: text/02_related_work.tex
\section{Related Work}

\textbf{Hierarchical GCRL.} Hierarchical reinforcement learning has long studied temporal abstraction and hierarchical control to decompose long-horizon decision making into subproblems at different temporal scales \citep{dayan1992feudal, sutton1999between}. With the advent of deep RL, a variety of multi-level architectures have been proposed in which a higher-level controller specifies subgoals or temporally abstract decisions and a lower-level controller executes them through primitive actions \citep{kulkarni2016hierarchical, nachum2018data, levy2017learning}. Hierarchical decomposition has also been widely adopted in goal-conditioned RL, using high-level policies \citep{gupta2019relay, park2023hiql}, model-based planning \citep{li2022hierarchical}, or generative subgoal models \citep{haramati2026hierarchical} to select or generate intermediate goals. To alleviate the difficulty of long-horizon goal reaching, prior work has further reduced the effective horizon through temporally abstracted value learning or horizon reduction \citep{ahn2025optionaware, park2025horizon}, while more recent approaches generate multiple intermediate goals sequentially to form richer hierarchical structures \citep{choi2026chain}. \textcolor{black}{Other methods leverage intermediate goals during training while avoiding hierarchical execution at test time \citep{chane2021goal, zhou2025flattening}. In particular, SAW \citep{zhou2025flattening} learns a flat goal-conditioned policy through advantage-weighted policy bootstrapping using intermediate goals along trajectories. IGIS shares this training-time use of intermediate goals and flat test-time execution with SAW. However, while SAW focuses on directly learning a final-goal policy by leveraging subgoal-conditioned policies, IGIS distills intermediate-goal information into the distant-goal state-goal representation to learn a scorer that replaces the critic for policy extraction and improves primitive-action discrimination.}

% Other methods exploit intermediate goals during training while removing hierarchical execution at test time and learning a flat final-goal policy \citep{chane2021goal, zhou2025flattening}. Similar to this latter line of work, our method uses intermediate-goal information during training while performing flat action selection at inference, but uses intermediate goals as training-time representation supervision rather than policy-level guidance.

\textbf{Flat Long-Horizon GCRL.} To directly address distant goals without explicit hierarchy, a broad class of goal-conditioned RL methods learns long-horizon goal-reaching structure through values, distances, or representations. Probabilistic and contrastive approaches \citep{eysenbach2020c, eysenbach2022contrastive, zheng2024contrastive} learn the relationship between current state-action pairs and future goals, thereby encoding long-horizon goal-reaching information in values or representations. Another major line of work exploits quasimetric structure and triangle inequalities in goal-reaching values or temporal distances \citep{liu2023metric, wang2023optimal, myers2024learning}, with more recent methods combining successor representations with quasimetric distances \citep{myers2025offline} or using multistep returns \citep{zheng2025multistep} to improve long-horizon estimation. \textcolor{black}{Taking a different approach, TRL \citep{park2026transitive} highlights the limitations of conventional TD learning and instead proposes divide-and-conquer value updates using intermediate states. While these approaches primarily aim to improve long-horizon value or distance estimation, IGIS instead focuses on learning a scorer that better discriminates among primitive actions for distant goals.}

\textbf{Goal Representation Learning.} Goal-conditioned RL has explored learned representations that capture dynamics or temporal structure rather than treating goals merely as conditioning inputs. Bilinear Value Networks factorize goal-conditioned values into the interaction between state-action and state-goal representations \citep{hong2022bilinear}, while other approaches \citep{lawson2026self, myers2025temporal, park2026dual} learn goal representations that capture temporal or dynamical structure relevant to goal-directed control. More recent work has questioned whether accurate goal-reaching values or representations necessarily translate into effective primitive-action discrimination, proposing action-sufficient representations learned through actor objectives \citep{hyeon2026action} or action scores that combine global goal-reaching representations with local action-effect information \citep{zemtsov2026dual}. Our method shares this view of primitive-action discrimination for distant goals as a distinct challenge. However, IGIS differs by distilling intermediate-goal information into the distant-goal representation and using it for primitive-action scoring.

%% file: text/03_Preliminaries.tex
\section{Preliminaries}

\subsection{Problem Setting}

We consider a controlled Markov process defined by a state space $\mathcal S$, an action space $\mathcal A$, and transition dynamics $p(s' \mid s,a)$. Goals lie in the same space as states, i.e., $g\in\mathcal S$, and we use a discount factor $\gamma\in(0,1)$. We assume access only to a reward-free trajectory dataset $\mathcal D=\{\tau^{(i)}\}_i$, where $\tau=(s_0,a_0,s_1,a_1,\ldots,s_T)$, collected by an arbitrary behavior policy, with no additional environment interaction. The objective of offline goal-conditioned reinforcement learning is to learn a goal-conditioned policy $\pi(a\mid s,g)$ for reaching a given goal $g$ from state $s$. We adopt a hitting-time formulation in which the agent receives a reward upon first reaching the goal and then transitions to an absorbing state \citep{wang2023optimal}. We denote by $Q^\pi(s,a,g)$ the discounted goal-reaching return obtained by taking action $a$ at state $s$ and subsequently following policy $\pi$. We write the learned critic simply as $Q(s,a,g)$. In deterministic environments, $d^\ast(s,g)$ denotes the minimum number of steps required to reach $g$ from $s$. The corresponding optimal state value satisfies $V^\ast(s,g)=\gamma^{d^\ast(s,g)}$, allowing goal-conditioned values to be interpreted as discounted temporal reachability.

\subsection{Transitive RL}
\label{preliminaries:trl}

Transitive RL (TRL) \citep{park2026transitive} learns long-horizon values in a divide-and-conquer manner by exploiting the temporal-distance structure of goal-reaching problems. In the deterministic setting, the optimal temporal distance satisfies the triangle inequality $d^\ast(s,g)\le d^\ast(s,w)+d^\ast(w,g)$ for an intermediate state $w$. Using $V^\ast(s,g)=\gamma^{d^\ast(s,g)}$, this can be expressed as the multiplicative value relation $V^\ast(s,g)\ge V^\ast(s,w)V^\ast(w,g)$. This relation implies that a distant goal-reaching relation can be decomposed into two shorter-horizon relations, $s\!\rightarrow\!w$ and $w\!\rightarrow\!g$. TRL applies this idea to action-value learning by sampling an intermediate state $w$ between $s$ and $g$ from the same trajectory, and letting $a_w$ denote the dataset action at $w$. It then constructs the transitive target

\begin{equation}
    y_{\mathrm{TRL}} = \bar Q(s,a,w)\bar Q(w,a_w,g).
\end{equation}

When one of the two segments is one-step long, the corresponding learned prediction is replaced with the known discount to ground the target. The resulting practical TRL objective can be written as

\begin{equation}
\label{preliminaries:eq:trl_objective}
    \mathcal L_{\mathrm{TRL}} = \mathbb E_{\tau\sim\mathcal{D}}\!\left[ \omega_d\, D_\kappa\!\left(Q(s,a,g),y_{\mathrm{TRL}}\right) \right],
\end{equation}

where $D_\kappa(x,y)=|\kappa-\mathbb I(x>y)|D(x,y)$ is the expectile-weighted variant of a regression loss $D$, and $\omega_d$ is a distance-based weight that emphasizes shorter-horizon relations. In the original TRL experiments, BCE is used as the loss function $D$.

\subsection{Bilinear Value Networks}

Bilinear Value Networks (BVN) \citep{hong2022bilinear} factorize a goal-conditioned action value as the dot product of two vector representations instead of using a monolithic goal-conditioned critic:

\begin{equation}
    Q(s,a,g)=\phi(s,a)^\top\psi(s,g).
\end{equation}

This factorization was originally introduced to improve data efficiency and generalization across goals by separating local action-dependent dynamics from the relation between the current state and the goal. Here, $\phi(s,a)$ is a state-action representation that captures the local effect of taking action $a$ at the current state, while $\psi(s,g)$ is a state-goal representation that captures the long-horizon relation between the current state and the goal. The scalar value $Q(s,a,g)$ is therefore determined by the interaction between action-dependent and state-goal information. Importantly, $\psi$ depends on both $s$ and $g$, rather than on $g$ alone, allowing it to represent goal-reaching relations that vary with the current state.

\subsection{Policy Extraction}

After learning a goal-conditioned critic $Q(s,a,g)$, policy extraction uses the critic to select actions with high predicted value. Two commonly used approaches are reparameterized gradients and rejection sampling. Reparameterized gradients train a Gaussian goal-conditioned policy with the DDPG+BC objective \citep{park2024value}

\begin{equation}
\label{prelim:eq:rpg}
    J_{\mathrm{DDPG+BC}}(\pi)
    =
    \mathbb E_{
        s,a,g\sim\mathcal D,\;
        a_\pi\sim\pi(\cdot\mid s,g)
    }\!\left[
        Q(s,a_\pi,g)
        +
        \alpha \log \pi(a\mid s,g)
    \right],
\end{equation}

which maximizes the critic value of a reparameterized action $a_\pi$ while using the behavior-cloning term, weighted by $\alpha$, to discourage the policy from deviating excessively from the offline data distribution. Rejection sampling \citep{hansen2023idql} instead draws multiple candidate actions from a behavior policy $\pi_\beta$ and selects the one with the highest critic value:

\begin{equation}
\label{prelim:eq:frs}
    \pi(s,g)
    \overset{d}{=}
    \argmax_{a_1,\ldots,a_N:\,a_i\sim\pi_\beta(a\mid s,g)}
    Q(s,a_i,g).
\end{equation}

The behavior policy $\pi_\beta$ can be implemented with an expressive generative model, such as a diffusion \citep{ho2020denoising} or flow-based policy \citep{park2025flow}, to capture multimodal action distributions.

%% file: text/04_methods.tex
\section{Intermediate-Goal-Informed Scorer}

We propose the Intermediate-Goal-Informed Scorer (IGIS), which leverages intermediate-goal information to improve primitive-action discrimination for distant goals in offline GCRL. While the relationship between a distant goal and the current primitive action can be indirect, intermediate goals along a trajectory can provide shorter-horizon information that is more directly related to the current action. To exploit such information for action evaluation, IGIS uses a goal-conditioned action scorer that evaluates primitive actions through the dot product between a state-action representation and a state-goal representation. The key idea of IGIS is to distill the representation of an intermediate goal selected from a dataset trajectory into the state-goal representation used by the scorer. In this way, the scorer incorporates both final-goal information and the shorter-horizon information provided by intermediate goals, enabling more effective discrimination among primitive actions for distant goals during actor learning and action selection. Since intermediate goals are used only as training-time supervision, IGIS requires neither explicit subgoal generation nor hierarchical execution at test time. Section \ref{method:Transitive Bilinear Critic} introduces the transitive bilinear critic, Section \ref{method:Intermediate-Goal Representation Distillation} describes intermediate-goal representation distillation, and Section \ref{method:Action Scoring and Selection} explains action scoring and selection using the learned scorer.

\subsection{Transitive Bilinear Critic}
\label{method:Transitive Bilinear Critic}

IGIS builds on the transitive value learning of TRL \citep{park2026transitive} and parameterizes the goal-conditioned critic in a bilinear form \citep{hong2022bilinear}. This decomposes the critic into a state-action representation $\phi(s,a)$ and a state-goal representation $\psi(s,g)$. To preserve the probability-valued formulation of TRL, we parameterize the two representations as

\begin{equation}
    \phi(s,a)=\operatorname{softmax}(f_\phi(s,a)),\qquad
    \psi(s,g)=\sigma(f_\psi(s,g)),
\end{equation}

where $\sigma$ denotes the sigmoid function, so that $Q(s,a,g)\in(0,1)$.

Using the transitive objective defined in Equation \ref{preliminaries:eq:trl_objective}, we define the critic loss under the bilinear parameterization as

\begin{equation}
    \mathcal L_{\mathrm{critic}}
    =
    \mathbb E_{\tau\sim\mathcal{D}}\!\left[
    \omega_d
    D_\kappa\!\left(
    \phi(s,a)^\top\psi(s,g),
    y_{\mathrm{TRL}}
    \right)
    \right].
\end{equation}

Here, $y_{\mathrm{TRL}}$, $D_\kappa$, and $\omega_d$ denote the transitive target, asymmetric loss, and distance-based weight defined in Section \ref{preliminaries:trl}, respectively. The target critic used to construct $y_{\mathrm{TRL}}$ follows the same bilinear parameterization as the online critic.

\subsection{Intermediate-Goal Representation Distillation}
\label{method:Intermediate-Goal Representation Distillation}

The bilinear critic evaluates primitive actions through the dot product between the state-action representation $\phi(s,a)$ and the state-goal representation $\psi(s,g)$. The key idea of IGIS is to incorporate information from intermediate goals, which are more directly related to the current action, into the state-goal representation for a distant goal. The resulting representation is then used to construct a scorer that can better discriminate among primitive actions. To this end, rather than using the intermediate goal $w$ involved in transitive critic learning only for scalar target construction, IGIS combines its representation $\psi(s,w)$ with the final-goal representation $\psi(s,g)$ to form a representation target, which is then distilled into a separate state-goal representation $\tilde{\psi}(s,g)$ for action scoring.

Not every sampled intermediate goal explains the current $(s,a,g)$ relation equally well. We therefore use the transitive relation from TRL to measure the relevance of each $w$:

\begin{equation}
\label{method:eq:rho}
    \rho(s,a,w,g) = \operatorname{clip}\!\left( \frac{Q(s,a,w)Q(w,a_w,g)} {Q(s,a,g)+\epsilon}, 0,1 \right).
\end{equation}

The numerator is the transitive estimate constructed through $w$, while the denominator is the critic's direct value estimate for $g$. As $\rho$ approaches 1, $w$ is considered to better explain the current $(s,a,g)$ relation, and its representation is therefore used as stronger supervision.

Using this relevance, we construct the representation target as

\begin{equation}
\label{method:eq:tgt}
    \psi_{\mathrm{tgt}} = (1-\lambda\rho)\psi(s,g) + \lambda\rho\,\psi(s,w).
\end{equation}

Here, $\rho$ controls the contribution of $\psi(s,w)$ according to how well the sampled intermediate goal explains the current relation. As $\rho$ increases, the intermediate-goal representation contributes more strongly to the target, whereas a smaller $\rho$ keeps the target closer to $\psi(s,g)$. The coefficient $\lambda\in[0,1]$ limits the contribution of the intermediate-goal representation to at most $\lambda$, while keeping the coefficient on $\psi(s,g)$ at least $1-\lambda$. We provide a simple interpretation of how this representation interpolation affects action scoring in Appendix \ref{appendix:interpretation}.

To encourage the distilled representation to match this target, we define the representation-level distillation loss as

\begin{equation}
    \mathcal L_{\mathrm{distill}} = \mathbb E_{\tau\sim\mathcal{D}}\!\left[ D_{\mathrm{rep}} \left( \tilde{\psi}(s,g), \operatorname{sg}[\psi_{\mathrm{tgt}}] \right) \right],
\end{equation}

where $\operatorname{sg}[\cdot]$ denotes the stop-gradient operator. $D_{\mathrm{rep}}$ denotes the representation-level distillation loss, for which we use component-wise binary cross-entropy (BCE). The transitive bilinear critic and the distilled state-goal representation are jointly optimized with the combined objective

\begin{equation}
\label{method:eq:overall_obj}
    \mathcal L = \mathcal L_{\mathrm{critic}} + \mathcal L_{\mathrm{distill}}.
\end{equation}

\subsection{Action Scoring and Selection}
\label{method:Action Scoring and Selection}

The distilled state-goal representation $\tilde{\psi}(s,g)$ is combined with the critic's state-action representation $\phi(s,a)$ to define a goal-conditioned scorer $C$ for evaluating primitive actions:

\begin{equation}
\label{method:eq:c}
    C(s,a,g)=\phi(s,a)^\top\tilde{\psi}(s,g).
\end{equation}

While the transitive bilinear critic $Q(s,a,g)$ introduced in Section \ref{method:Transitive Bilinear Critic} is used for long-horizon value learning, $C(s,a,g)$ is used directly for primitive-action learning and selection. IGIS replaces the evaluator used during policy extraction from $Q$ to $C$, while following TRL with both reparameterized gradients and rejection sampling. Details on how $C$ is used with reparameterized gradients and rejection sampling are provided in Appendix \ref{appendix:policy_extraction}. Importantly, the intermediate goal $w$ is not used directly during inference. IGIS evaluates and selects goal-conditioned actions using only $\phi(s,a)$ and the learned $\tilde{\psi}(s,g)$, requiring neither subgoal generation nor hierarchical execution at test time. Pseudocode for IGIS is provided in Algorithm \ref{alg:igis}.

%% file: text/05_experiments.tex
\section{Experiments}

In our experiments, we evaluate whether IGIS improves primitive-action selection for distant final goals in long-horizon offline GCRL. In particular, on challenging long-horizon locomotion and manipulation tasks, we investigate \textcolor{black}{four} questions: (1) whether IGIS improves overall goal-reaching performance compared with a diverse set of existing offline GCRL baselines (Sections \ref{experiments:comparison_baselines} and \ref{experiments:additional_ogbench}), (2) whether the observed performance differences arise from intermediate-goal representation distillation rather than simply replacing the TRL critic with a bilinear architecture (Section \ref{experiments:architecture}), (3) how the mixing strength $\lambda$, which controls the contribution of intermediate-goal information, affects performance and how this effect varies across tasks (Section \ref{experiments:rho}), \textcolor{black}{and (4) whether IGIS improves primitive-action score separation for distant goals through representation distillation (Section \ref{experiments:action_dispersion})}. Before presenting these results, Section \ref{experiments:env_setup} describes the experimental setup, including the environments, baselines, and training and evaluation protocols.

\subsection{Experimental Setup}
\label{experiments:env_setup}

\textbf{Tasks and Environments.} We conduct experiments on challenging long-horizon locomotion and manipulation environments from OGBench \citep{park2025ogbench}. Specifically, we evaluate on \texttt{humanoidmaze-giant-navigate}, \texttt{puzzle-4x5-play}, \texttt{puzzle-4x6-play}, and \texttt{cube-quadruple-play} using the corresponding 100M-transition dataset for each environment. These tasks require long action sequences to reach distant goals and span both locomotion and manipulation, allowing us to evaluate the method across different forms of long-horizon control. They are also well aligned with our problem setting, where the relation between the current primitive action and the final goal becomes increasingly indirect over long horizons. In \texttt{humanoidmaze-giant}, the agent controls a high-dimensional humanoid robot to navigate a large maze and reach a designated goal. In \texttt{puzzle-4x5} and \texttt{puzzle-4x6}, a robotic arm presses multiple buttons to solve a Lights Out–style puzzle, requiring a sequence of coordinated interactions. In \texttt{cube-quadruple}, a robotic arm must sequentially manipulate four cubes, requiring compositional long-horizon control. \textcolor{black}{In addition to these challenging long-horizon environments, we evaluate IGIS on 50 goal-reaching tasks across 10 additional OGBench environments to assess its performance across a broader range of tasks. Unlike the 100M-transition datasets used in our long-horizon experiments, these evaluations use standard-size OGBench datasets. Descriptions of the additional environments are provided in Appendix \ref{appendix:additional_env_info}.}

\input{figures_tables/fig_table_text/fig_env}

\textbf{Baselines.} We compare IGIS against a diverse set of offline GCRL baselines, grouped into three categories. First, we include standard flat offline GCRL methods: GCFQL \citep{park2025flow}, GCIQL \citep{kostrikov2021offline}, SAC+BC \citep{park2025horizon}, and CRL \citep{eysenbach2022contrastive}. Second, we compare against flat long-horizon value/distance learning methods, QRL \citep{wang2023optimal} and TRL \citep{park2026transitive}, which learn long-horizon goal-reaching relations without an explicit hierarchy. Finally, we include hierarchical or subgoal-based approaches that leverage intermediate goals or subgoal-conditioned structure: HIQL \citep{park2023hiql} and SAW \citep{zhou2025flattening}. Detailed algorithmic descriptions and implementation settings for all baselines are provided in Appendix \ref{appendix:baselines}. For both TRL and IGIS, we use rejection sampling on the Puzzle environments and reparameterized gradients on the remaining environments for action selection.

\textbf{Training and Evaluation Protocol.} We train all methods for 1M gradient steps. Evaluation is conducted on five predefined goals for each environment, with 15 rollouts per goal to measure the success rate. We report final performance by averaging the success rates measured at 800k, 900k, and 1M training steps.

\textbf{Oracle Goal Representation Setting.} All experiments use the oracle goal representations provided by OGBench. For QRL, TRL, and IGIS, we follow TRL’s oracle-distillation setting, where long-horizon learning is performed using full goal observations and the learned information is distilled into an action-selection module conditioned on the oracle goal representation. Detailed distillation procedures and implementation settings are provided in Appendix \ref{appendix:oracle_repr}.

\subsection{Comparison with Offline GCRL Baselines}
\label{experiments:comparison_baselines}

Table \ref{table:baseline_all} compares IGIS with a diverse set of offline GCRL baselines to evaluate whether using intermediate-goal information as training-time representation supervision translates into improved long-horizon goal-reaching performance. Unlike hierarchical or subgoal-based approaches, IGIS does not generate or execute intermediate goals as test-time subgoals, but instead internalizes their information into the final-goal action-scoring representation.

\input{figures_tables/fig_table_text/table_baselines_all}

\textbf{Humanoidmaze.} IGIS attains the highest overall performance on \texttt{humanoidmaze-giant}. This environment requires both high-dimensional humanoid control and an extremely long navigation horizon, making the relation between the current primitive action and the final outcome increasingly indirect as the goal becomes more distant. Thus, it is important not only to learn long-horizon goal relations, but also to translate them into effective primitive-action discrimination. By propagating intermediate-goal information into the final-goal action-scoring representation, IGIS can exploit shorter-horizon information that is more directly connected to the current action, which appears particularly beneficial in this setting.

\textbf{Puzzle.} IGIS also performs strongly on both Puzzle environments, with a particularly clear advantage on the more challenging \texttt{puzzle-4x6}. These tasks require a robot arm to combine multiple button interactions to solve a Lights Out–style puzzle, involving multiple possible action sequences and long-range dependencies. On the relatively easier \texttt{puzzle-4x5}, both IGIS and TRL reach near-saturated performance, leaving little room for differentiation. In contrast, on \texttt{puzzle-4x6}, IGIS outperforms both the competing baselines and TRL. As the puzzle becomes larger, the longer-range dependencies among button interactions make it more difficult to determine how the current action affects the final configuration. These results suggest that intermediate-goal information can provide useful learning signals even in complex long-horizon manipulation.

\textbf{Cube.} Among flat methods, IGIS achieves the strongest performance on \texttt{cube-quadruple}. This suggests that intermediate-goal representation supervision can also be beneficial for multi-stage manipulation while retaining flat action selection at test time. IGIS also achieves performance comparable to HIQL, a representative hierarchical baseline. Notably, cube-quadruple requires several distinct object-manipulation behaviors to be executed sequentially, making it a challenging setting for flat goal-conditioned control. The competitive performance of IGIS therefore suggests that intermediate-goal information can be effectively incorporated during training without requiring explicit temporal decomposition at test time.

\subsection{Evaluation on Additional OGBench Tasks}
\label{experiments:additional_ogbench}

\input{figures_tables/fig_table_text/fig_additional_results}

\textcolor{black}{Unlike the four challenging long-horizon environments evaluated above, the additional OGBench environments include goal-reaching tasks with relatively shorter horizons. Here, we examine whether the performance gains of IGIS are limited to particularly challenging long-horizon tasks or also extend to more typical goal-reaching tasks. Figure \ref{fig:additional_env_plot} presents the average success rates across 50 tasks from 10 OGBench environments. IGIS achieves the highest average success rate of 63\%, outperforming both GCFQL and TRL (55\%) by 8 percentage points. These results indicate that IGIS can achieve strong goal-reaching performance across a broader range of OGBench tasks, beyond the challenging long-horizon settings considered above. Full results for individual environments are provided in Appendix \ref{appendix:additional_ogbench_results}.}

\subsection{Effect of Bilinear Factorization and Intermediate-Goal Distillation}
\label{experiments:architecture}

We compare TRL, TRL with its critic replaced by a bilinear value network but without intermediate-goal representation distillation (TRL+BVN), and IGIS to determine whether the performance gains arise simply from the bilinear critic architecture or from intermediate-goal representation distillation (Table \ref{table:ablation_bvn}). BVN was originally proposed to improve data efficiency and generalization across goals by separating state-action and state-goal representations, allowing local dynamics to be reused across different goals. Applying BVN to TRL alone yields task-dependent effects. On \texttt{puzzle}, the same button dynamics must support multiple goal configurations, making BVN's inductive bias of separating state-action and state-goal structure potentially beneficial. Similarly, \texttt{cube} requires composing multiple manipulation behaviors, where reusing local action effects across different goals can be advantageous. In contrast, \texttt{humanoidmaze} is dominated by high-dimensional control and extremely long horizons, where bilinear factorization for goal generalization alone may be insufficient for effective distant-goal primitive-action discrimination, as reflected by the lower performance of TRL+BVN compared with TRL in this environment. In comparison, IGIS consistently outperforms TRL+BVN across all three environments, suggesting that the bilinear representation structure alone is not sufficient and that using intermediate-goal information as additional supervision for the final-goal representation provides further benefits.

\input{figures_tables/fig_table_text/table_network_ablation}

\subsection{Mixing Strength Ablation}
\label{experiments:rho}

\input{figures_tables/fig_table_text/table_rho_ablation}

The $\lambda$ ablation (Table \ref{table:ablation_lambda}) shows that the appropriate contribution of intermediate-goal information varies across tasks. In \texttt{humanoidmaze}, performance improves as $\lambda$ increases, suggesting that stronger supervision is beneficial because intermediate goals provide shorter-horizon signals that are more directly connected to the current action than the distant final goal. In contrast, strongly incorporating intermediate-goal information is not always beneficial in \texttt{cube} and \texttt{puzzle}. In manipulation tasks, even when trajectories reach the same final goal, the intermediate states and manipulation sequences observed in the dataset can vary substantially. As a result, overly emphasizing the intermediate goal from a particular trajectory may bias the representation toward path-specific information, making it more important to retain information about the final goal. This trend is consistent with the observation that an intermediate value of $\lambda$ works better on \texttt{cube}, whereas a smaller value is preferred on \texttt{puzzle}. Overall, these results indicate that the appropriate strength of intermediate-goal supervision depends on the characteristics of each environment.

\subsection{\textcolor{black}{Action-Score Dispersion Analysis}}
\label{experiments:action_dispersion}

\input{figures_tables/fig_table_text/fig_action_dispersion_task1}

\textcolor{black}{To further examine whether IGIS provides a discriminative scoring signal for distant goals, we analyze the dispersion of action scores in \texttt{humanoidmaze-giant}. We compare IGIS with $\lambda=1$, IGIS with $\lambda=0$, and TRL on the same state-goal pairs and candidate actions sampled along successful evaluation trajectories. Figure \ref{fig:action_dispersion_single} illustrates how the mean pairwise action-score differences vary with goal distance, measured by the remaining steps to success. IGIS with $\lambda=1$ maintains greater action-score separation for distant goals. In contrast, IGIS with $\lambda=0$ and TRL show limited score separation for distant goals, with larger differences emerging only as the agent approaches the goal. This observation is consistent with our central premise that distilling shorter-horizon, action-relevant information into the distant-goal representation can improve primitive-action discrimination. The complete results across all five evaluation tasks, along with the diagnostic setup and metric definition, are provided in Appendix \ref{appendix:action_dispersion}.}

%% file: figures_tables/fig_table_text/fig_env.tex
\begin{figure*}[t]
    \centering
    \includegraphics[width=0.95\textwidth]{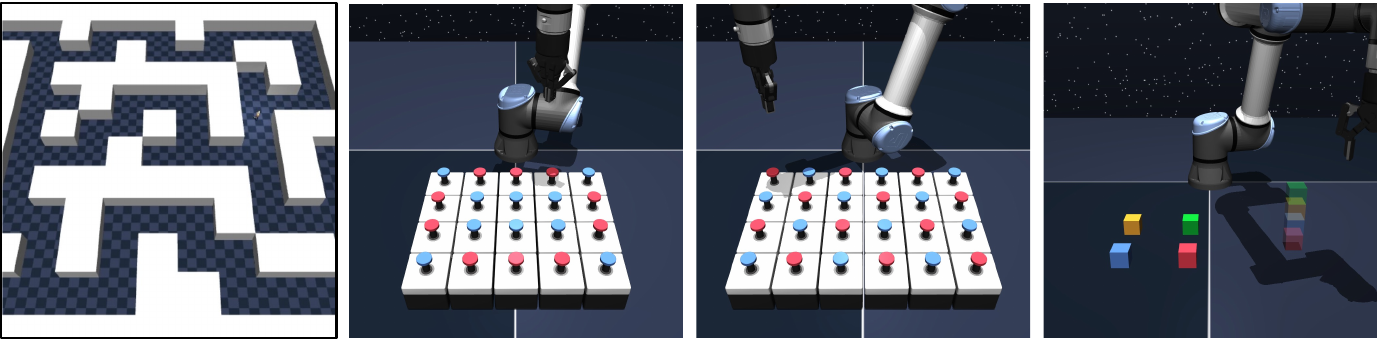}
    \caption{
        \textbf{OGBench tasks.} We evaluate IGIS on challenging long-horizon locomotion and manipulation environments: \texttt{humanoidmaze-giant-navigate}, \texttt{puzzle-4x5-play}, \texttt{puzzle-4x6-play}, and \texttt{cube-quadruple-play}.
    }
    \label{fig:env}
    % \vspace{-10pt}
\end{figure*}

%% file: figures_tables/fig_table_text/table_baselines_all.tex
\begin{table*}[t]
  \captionsetup{skip=8pt}
  \caption{\textbf{Per-task comparison with offline goal-conditioned RL baselines.}
  Bold values indicate performance values within a 5-point range of the maximum in each row.
  Standard deviations across 4 random seeds are shown.}
  \label{table:baseline_all}
  \centering

  \setlength{\tabcolsep}{2.5pt}
  \renewcommand{\arraystretch}{1.05}

  % Center each value around the \pm symbol.
  \newcommand{\res}[2]{%
    \makebox[1.6em][r]{#1}%
    {\scriptsize$\pm$}%
    \makebox[1.6em][l]{\scriptsize #2}%
  }
  \newcommand{\bres}[2]{%
    \makebox[1.6em][r]{\textbf{#1}}%
    {\scriptsize$\pm$}%
    \makebox[1.6em][l]{\scriptsize #2}%
  }

  \begin{adjustbox}{max width=\textwidth}
    \small
    \begin{tabular}{llccccccccc}
      \toprule
      \textbf{Environment} &
      \textbf{Task} &
      \textbf{GCFQL} &
      \textbf{GCIQL} &
      \textbf{SAC+BC} &
      \textbf{CRL} &
      \textbf{QRL} &
      \textbf{SAW} &
      \textbf{HIQL} &
      \textbf{TRL} &
      \textbf{IGIS} \\
      \midrule

      \multirow{6}{*}{humanoidmaze-giant}
      & Task1
      & \res{1}{1}
      & \res{2}{2}
      & \res{4}{2}
      & \res{2}{1}
      & \res{7}{1}
      & \res{50}{11}
      & \res{8}{3}
      & \res{43}{21}
      & \bres{94}{4} \\

      & Task2
      & \res{4}{3}
      & \res{6}{2}
      & \res{13}{5}
      & \res{11}{10}
      & \res{11}{4}
      & \res{87}{4}
      & \res{32}{18}
      & \res{85}{5}
      & \bres{98}{1} \\

      & Task3
      & \res{0}{0}
      & \res{3}{3}
      & \res{4}{4}
      & \res{5}{4}
      & \res{17}{3}
      & \res{42}{13}
      & \res{21}{9}
      & \res{63}{13}
      & \bres{91}{5} \\

      & Task4
      & \res{0}{0}
      & \res{2}{2}
      & \res{2}{2}
      & \res{1}{1}
      & \res{8}{5}
      & \res{46}{4}
      & \res{8}{4}
      & \res{89}{6}
      & \bres{98}{1} \\

      & Task5
      & \res{0}{0}
      & \res{2}{2}
      & \res{1}{1}
      & \res{8}{3}
      & \res{27}{13}
      & \res{42}{7}
      & \res{25}{16}
      & \bres{95}{7}
      & \bres{100}{0} \\

      \cmidrule(lr){2-11}

      & Overall
      & \res{1}{1}
      & \res{3}{1}
      & \res{5}{1}
      & \res{5}{3}
      & \res{14}{2}
      & \res{53}{3}
      & \res{19}{8}
      & \res{75}{7}
      & \bres{96}{1} \\

      \midrule

      \multirow{6}{*}{puzzle-4x5}
      & Task1
      & \res{55}{36}
      & \bres{99}{2}
      & \res{91}{10}
      & \res{1}{1}
      & \res{0}{0}
      & \res{1}{1}
      & \res{38}{19}
      & \bres{100}{0}
      & \bres{100}{0} \\

      & Task2
      & \res{0}{0}
      & \res{0}{0}
      & \res{0}{0}
      & \res{0}{0}
      & \res{0}{0}
      & \res{0}{0}
      & \res{1}{1}
      & \bres{100}{0}
      & \bres{99}{1} \\

      & Task3
      & \res{0}{0}
      & \res{0}{0}
      & \res{0}{0}
      & \res{0}{0}
      & \res{0}{0}
      & \res{0}{0}
      & \res{0}{0}
      & \bres{99}{1}
      & \bres{98}{2} \\

      & Task4
      & \res{0}{0}
      & \res{0}{0}
      & \res{0}{0}
      & \res{0}{0}
      & \res{0}{0}
      & \res{0}{0}
      & \res{0}{0}
      & \bres{100}{0}
      & \bres{99}{1} \\

      & Task5
      & \res{0}{0}
      & \res{0}{0}
      & \res{0}{0}
      & \res{0}{0}
      & \res{0}{0}
      & \res{0}{0}
      & \res{0}{0}
      & \bres{94}{5}
      & \bres{99}{1} \\

      \cmidrule(lr){2-11}

      & Overall
      & \res{11}{7}
      & \res{20}{0}
      & \res{18}{2}
      & \res{0}{0}
      & \res{0}{0}
      & \res{0}{0}
      & \res{8}{4}
      & \bres{99}{1}
      & \bres{99}{1} \\

      \midrule

      \multirow{6}{*}{puzzle-4x6}
      & Task1
      & \res{44}{11}
      & \res{63}{10}
      & \res{43}{13}
      & \res{0}{0}
      & \res{0}{0}
      & \res{2}{2}
      & \res{33}{19}
      & \bres{100}{0}
      & \bres{100}{0} \\

      & Task2
      & \res{1}{1}
      & \res{0}{0}
      & \res{0}{0}
      & \res{1}{1}
      & \res{0}{0}
      & \res{1}{1}
      & \res{1}{1}
      & \res{51}{13}
      & \bres{98}{2} \\

      & Task3
      & \res{0}{0}
      & \res{0}{0}
      & \res{0}{0}
      & \res{0}{0}
      & \res{0}{0}
      & \res{0}{0}
      & \res{0}{0}
      & \res{56}{16}
      & \bres{94}{4} \\

      & Task4
      & \res{0}{0}
      & \res{0}{0}
      & \res{0}{0}
      & \res{0}{0}
      & \res{0}{0}
      & \res{0}{0}
      & \res{0}{0}
      & \res{27}{16}
      & \bres{62}{14} \\

      & Task5
      & \bres{0}{0}
      & \bres{0}{0}
      & \bres{0}{0}
      & \bres{0}{0}
      & \bres{0}{0}
      & \bres{0}{0}
      & \bres{0}{0}
      & \bres{0}{0}
      & \bres{0}{0} \\

      \cmidrule(lr){2-11}

      & Overall
      & \res{9}{2}
      & \res{13}{2}
      & \res{9}{3}
      & \res{0}{0}
      & \res{0}{0}
      & \res{0}{0}
      & \res{7}{4}
      & \res{47}{4}
      & \bres{71}{3} \\

      \midrule

      \multirow{6}{*}{cube-quadruple}
      & Task1
      & \res{84}{7}
      & \res{85}{8}
      & \res{53}{3}
      & \bres{93}{10}
      & \res{30}{21}
      & \res{1}{1}
      & \bres{91}{3}
      & \res{77}{15}
      & \res{84}{5} \\

      & Task2
      & \res{58}{12}
      & \res{60}{11}
      & \res{27}{6}
      & \res{74}{9}
      & \res{16}{17}
      & \res{0}{0}
      & \res{76}{6}
      & \res{66}{13}
      & \bres{95}{1} \\

      & Task3
      & \res{33}{2}
      & \res{36}{7}
      & \res{8}{6}
      & \res{36}{7}
      & \res{7}{3}
      & \res{0}{0}
      & \res{57}{8}
      & \res{49}{14}
      & \bres{63}{8} \\

      & Task4
      & \res{4}{2}
      & \res{6}{2}
      & \res{3}{1}
      & \res{7}{1}
      & \res{0}{0}
      & \res{0}{0}
      & \bres{21}{9}
      & \res{8}{3}
      & \res{11}{7} \\

      & Task5
      & \res{21}{16}
      & \res{4}{4}
      & \res{2}{2}
      & \res{2}{3}
      & \res{1}{2}
      & \res{0}{0}
      & \bres{27}{6}
      & \res{6}{3}
      & \res{13}{10} \\

      \cmidrule(lr){2-11}

      & Overall
      & \res{40}{5}
      & \res{38}{3}
      & \res{19}{3}
      & \res{43}{2}
      & \res{11}{6}
      & \res{0}{0}
      & \bres{54}{2}
      & \res{41}{6}
      & \bres{53}{4} \\

      \midrule

      \multicolumn{2}{l}{\textbf{Average Overall}}
      & 15
      & 19
      & 13
      & 12
      & 6
      & 13
      & 22
      & 66
      & \textbf{80} \\

      \bottomrule
    \end{tabular}
  \end{adjustbox}

  \vspace{-5pt}
\end{table*}

%% file: figures_tables/fig_table_text/fig_additional_results.tex
\begin{figure*}[t]
    \centering
    \includegraphics[width=0.95\textwidth]{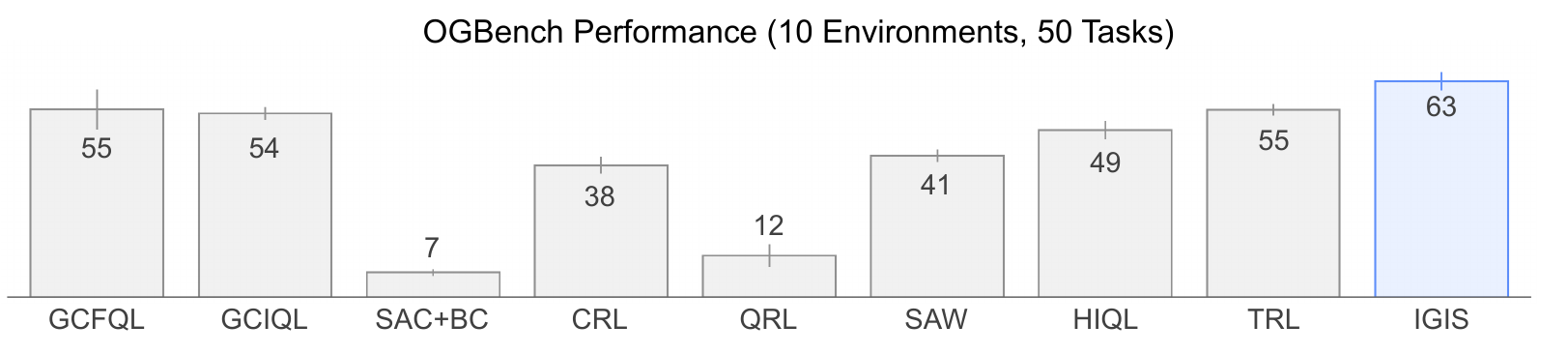}
    \caption{
        \textcolor{black}{\textbf{Performance on additional OGBench tasks.} Average success rates across 50 evaluation tasks from 10 OGBench environments. Results are averaged over four random seeds, and error bars indicate 95\% confidence intervals.}
    }
    \label{fig:additional_env_plot}
    % \vspace{-10pt}
\end{figure*}

%% file: figures_tables/fig_table_text/table_network_ablation.tex
\begin{table}[t]
  \captionsetup{skip=8pt}
  \caption{\textbf{Ablation of the bilinear critic and intermediate-goal representation distillation.}
  Bold values indicate performance values within a 5-point range of the maximum in each row.
  Standard deviations across 4 random seeds are shown.}
  \label{table:ablation_bvn}
  \centering

  \setlength{\tabcolsep}{6pt}
  \renewcommand{\arraystretch}{1.05}

  \begin{adjustbox}{max width=\columnwidth}
    \small
    \begin{tabular}{l c c c}
      \toprule
      \textbf{Environment} &
      \textbf{TRL} &
      \textbf{TRL+BVN} &
      \textbf{IGIS} \\
      \midrule

      humanoidmaze-giant &
      \makebox[3.2em][c]{%
        \makebox[1.2em][r]{75}
        {\scriptsize$\pm$}
        \makebox[1.2em][l]{\scriptsize 7}} &
      \makebox[3.2em][c]{%
        \makebox[1.2em][r]{61}
        {\scriptsize$\pm$}
        \makebox[1.2em][l]{\scriptsize 10}} &
      \makebox[3.2em][c]{%
        \makebox[1.2em][r]{\textbf{96}}
        {\scriptsize$\pm$}
        \makebox[1.2em][l]{\scriptsize 1}} \\

      puzzle-4x6 &
      \makebox[3.2em][c]{%
        \makebox[1.2em][r]{47}
        {\scriptsize$\pm$}
        \makebox[1.2em][l]{\scriptsize 4}} &
      \makebox[3.2em][c]{%
        \makebox[1.2em][r]{64}
        {\scriptsize$\pm$}
        \makebox[1.2em][l]{\scriptsize 5}} &
      \makebox[3.2em][c]{%
        \makebox[1.2em][r]{\textbf{71}}
        {\scriptsize$\pm$}
        \makebox[1.2em][l]{\scriptsize 3}} \\

      cube-quadruple &
      \makebox[3.2em][c]{%
        \makebox[1.2em][r]{41}
        {\scriptsize$\pm$}
        \makebox[1.2em][l]{\scriptsize 6}} &
      \makebox[3.2em][c]{%
        \makebox[1.2em][r]{\textbf{50}}
        {\scriptsize$\pm$}
        \makebox[1.2em][l]{\scriptsize 2}} &
      \makebox[3.2em][c]{%
        \makebox[1.2em][r]{\textbf{53}}
        {\scriptsize$\pm$}
        \makebox[1.2em][l]{\scriptsize 4}} \\

      \bottomrule
    \end{tabular}
  \end{adjustbox}

  % \vspace{-5pt}
\end{table}

%% file: figures_tables/fig_table_text/table_rho_ablation.tex
\begin{table}[t]
  \captionsetup{skip=8pt}
  \caption{\textbf{Ablation on the intermediate-goal mixing strength $\lambda$.}
  Bold values indicate performance values within a 5-point range of the maximum in each row.
  Standard deviations across 4 random seeds are shown.}
  \label{table:ablation_lambda}
  \centering

  \setlength{\tabcolsep}{6pt}
  \renewcommand{\arraystretch}{1.05}

  \begin{adjustbox}{max width=\columnwidth}
    \small
    \begin{tabular}{lccccc}
      \toprule
      \textbf{Environment} &
      \textcolor{black}{$\boldsymbol{\lambda=0}$} &
      $\boldsymbol{\lambda=0.25}$ &
      $\boldsymbol{\lambda=0.5}$ &
      $\boldsymbol{\lambda=0.75}$ &
      $\boldsymbol{\lambda=1.0}$ \\
      \midrule

      humanoidmaze-giant &
      \makebox[3.2em][c]{%
        \makebox[1.2em][r]{71}
        {\scriptsize$\pm$}
        \makebox[1.2em][l]{\scriptsize 7}} &
      \makebox[3.2em][c]{%
        \makebox[1.2em][r]{83}
        {\scriptsize$\pm$}
        \makebox[1.2em][l]{\scriptsize 5}} &
      \makebox[3.2em][c]{%
        \makebox[1.2em][r]{\textbf{92}}
        {\scriptsize$\pm$}
        \makebox[1.2em][l]{\scriptsize 4}} &
      \makebox[3.2em][c]{%
        \makebox[1.2em][r]{\textbf{95}}
        {\scriptsize$\pm$}
        \makebox[1.2em][l]{\scriptsize 3}} &
      \makebox[3.2em][c]{%
        \makebox[1.2em][r]{\textbf{96}}
        {\scriptsize$\pm$}
        \makebox[1.2em][l]{\scriptsize 1}} \\

      puzzle-4x6 &
      \makebox[3.2em][c]{%
        \makebox[1.2em][r]{\textbf{67}}
        {\scriptsize$\pm$}
        \makebox[1.2em][l]{\scriptsize 3}} &
      \makebox[3.2em][c]{%
        \makebox[1.2em][r]{\textbf{71}}
        {\scriptsize$\pm$}
        \makebox[1.2em][l]{\scriptsize 3}} &
      \makebox[3.2em][c]{%
        \makebox[1.2em][r]{62}
        {\scriptsize$\pm$}
        \makebox[1.2em][l]{\scriptsize 10}} &
      \makebox[3.2em][c]{%
        \makebox[1.2em][r]{57}
        {\scriptsize$\pm$}
        \makebox[1.2em][l]{\scriptsize 8}} &
      \makebox[3.2em][c]{%
        \makebox[1.2em][r]{47}
        {\scriptsize$\pm$}
        \makebox[1.2em][l]{\scriptsize 10}} \\

      cube-quadruple &
      \makebox[3.2em][c]{%
        \makebox[1.2em][r]{\textbf{51}}
        {\scriptsize$\pm$}
        \makebox[1.2em][l]{\scriptsize 2}} &
      \makebox[3.2em][c]{%
        \makebox[1.2em][r]{\textbf{51}}
        {\scriptsize$\pm$}
        \makebox[1.2em][l]{\scriptsize 4}} &
      \makebox[3.2em][c]{%
        \makebox[1.2em][r]{\textbf{53}}
        {\scriptsize$\pm$}
        \makebox[1.2em][l]{\scriptsize 4}} &
      \makebox[3.2em][c]{%
        \makebox[1.2em][r]{\textbf{52}}
        {\scriptsize$\pm$}
        \makebox[1.2em][l]{\scriptsize 4}} &
      \makebox[3.2em][c]{%
        \makebox[1.2em][r]{44}
        {\scriptsize$\pm$}
        \makebox[1.2em][l]{\scriptsize 4}} \\

      \bottomrule
    \end{tabular}
  \end{adjustbox}

  % \vspace{-5pt}
\end{table}

%% file: figures_tables/fig_table_text/fig_action_dispersion_task1.tex
\begin{wrapfigure}{r}{0.48\textwidth}
    \centering
    \vspace{-10pt}
    \includegraphics[width=\linewidth]
    {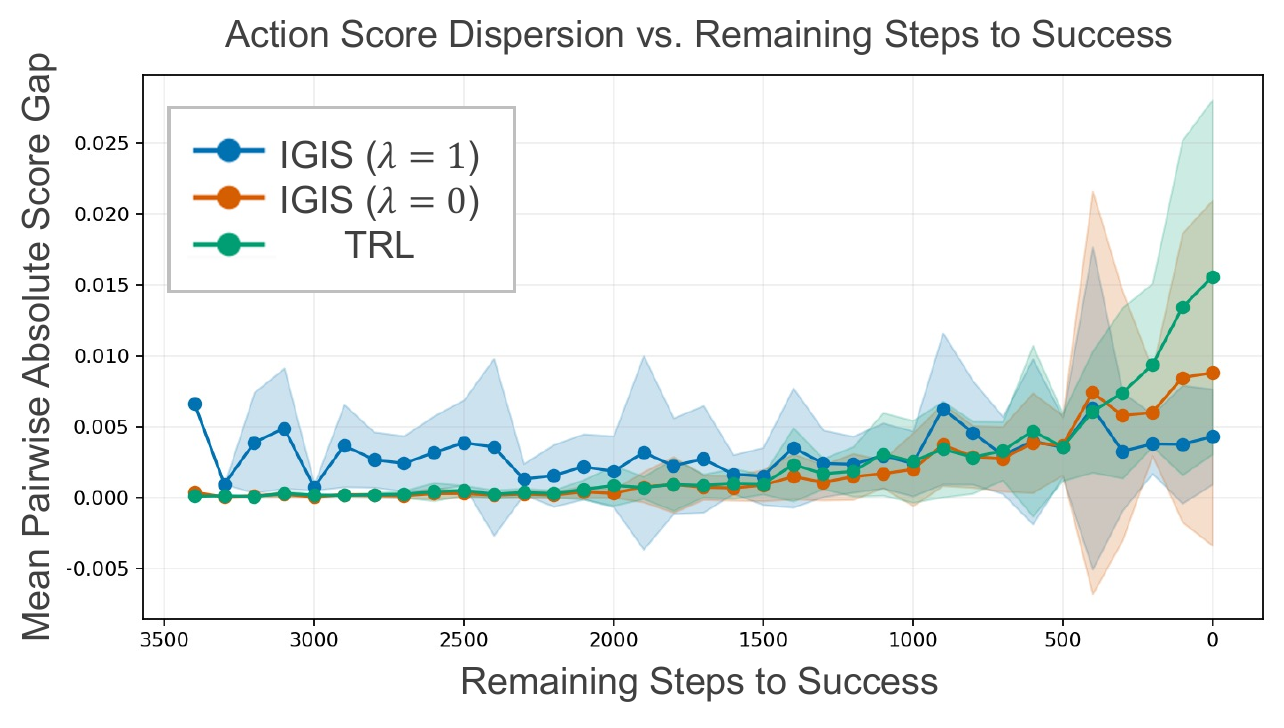}
    \caption{
        \textcolor{black}{
            \textbf{Action-score dispersion.}
            Mean pairwise score differences across remaining steps to success. Shaded regions indicate standard deviations across successful episodes.
        }
    }
    \label{fig:action_dispersion_single}
    \vspace{-10pt}
\end{wrapfigure}

%% file: text/06_conclusion.tex
\section{Conclusion}

In this work, we proposed the Intermediate-Goal-Informed Scorer (IGIS) to improve primitive-action discrimination for distant goals in long-horizon GCRL. IGIS uses intermediate goals as training-time supervision to distill shorter-horizon, action-relevant information into a state-goal representation, which is combined with a state-action representation for action scoring. This enables flat action selection using only the current state and goal at test time, without intermediate-goal generation or hierarchical execution. Experiments on long-horizon locomotion and manipulation benchmarks showed consistent gains over strong baselines, demonstrating the effectiveness of intermediate-goal representation distillation for distant-goal action learning. As future work, it would be valuable to develop adaptive mechanisms that determine how much intermediate-goal information should be incorporated based on the task or state. Another promising direction is to investigate hybrid approaches that retain IGIS's flat action scoring while selectively introducing explicit temporal decomposition for multi-stage tasks where sequential behavior structure is particularly important.

%% file: text/appendix/interpretation.tex
\section{Geometric Interpretation of Intermediate-Goal-Informed Scoring}
\label{appendix:interpretation}

IGIS defines its action scorer as the inner product between a state-action representation and a state-goal representation, $C(s,a,g)=\phi(s,a)^\top\tilde{\psi}(s,g)$. For two candidate actions $a_1$ and $a_2$ at the same state $s$, their score difference can be written as $\Delta C=(\phi(s,a_1)-\phi(s,a_2))^\top\tilde{\psi}(s,g)$. Thus, primitive-action discrimination is determined by how the state-goal representation evaluates the difference between the state-action representations induced by the candidate actions.

For a distant final goal $g$, the relation between the current primitive action and the goal can be long and indirect, and $\psi(s,g)$ may therefore provide only a weak distinction between candidate actions. In contrast, an intermediate goal $w$ along the trajectory is connected to the current action over a shorter horizon and can provide more direct information about which action is useful. We do not assume that every intermediate goal necessarily provides a better action distinction. Instead, IGIS uses the relevance $\rho$ of the sampled intermediate goal to control how strongly its information is incorporated.

Specifically, IGIS constructs a representation target by interpolating the final-goal representation $\psi(s,g)$ and the intermediate-goal representation $\psi(s,w)$. Letting $\alpha=\lambda\rho$,

\begin{equation}
    \psi_{\mathrm{tgt}}
    =
    (1-\alpha)\psi(s,g)
    +
    \alpha\psi(s,w).
\end{equation}

The final-goal representation therefore remains the anchor, while more relevant intermediate goals contribute more strongly to the target. In this sense, the intermediate-goal representation does not replace the final-goal representation, but instead provides additional supervision for learning the state-goal representation used for final-goal action scoring.

This construction also admits a simple interpretation in terms of action scores because the bilinear scorer is linear in the state-goal representation. For two candidate actions, let $\Delta C_g$ denote their score difference under the final-goal representation and $\Delta C_w$ the corresponding difference under the intermediate-goal representation. The target then induces

\begin{equation}
    \Delta C_{\mathrm{tgt}}
    =
    (1-\alpha)\Delta C_g
    +
    \alpha\Delta C_w.
\end{equation}

Thus, interpolating between the final-goal and intermediate-goal representations also interpolates the pairwise action-score difference with the same mixing ratio. When a relevant intermediate goal provides a more informative shorter-horizon distinction between candidate actions, this information is directly incorporated into the supervision for learning the final-goal state-goal representation.

This relation should be interpreted at the level of the tuple-specific teacher target $\psi_{\mathrm{tgt}}$. The learned representation $\tilde{\psi}(s,g)$ distills such targets across training samples, and therefore does not imply that every intermediate goal improves action discrimination or that each target is reproduced exactly. The key point is that IGIS transfers shorter-horizon action information from intermediate goals into the learning signal for the final-goal state-goal representation.

%% file: text/appendix/policy_extraction_details.tex
\section{Policy Extraction Details}
\label{appendix:policy_extraction}

IGIS uses the scorer $C(s,a,g)$ defined in Section~\ref{method:Action Scoring and Selection} for both reparameterized gradients and rejection sampling. For reparameterized-gradient policy extraction, an action $a_\pi \sim \pi(\cdot \mid s,g)$ generated by the policy is evaluated using $C(s,a_\pi,g)$. Since $C(s,a,g)\in(0,1)$ is a probability-valued score, we use the following logit-transformed score for the actor update rather than the raw score:

\begin{equation}
    z_C(s,a,g)
    =
    \operatorname{logit} C(s,a,g)
    =
    \log \frac{C(s,a,g)}{1-C(s,a,g)}.
\end{equation}

Because the logit transformation is monotonic in $C$, it preserves the action ordering while mitigating gradient attenuation that can arise when the probability-valued score approaches 0 or 1. The actor update then follows the same normalized objective as TRL:

\begin{equation}
    \mathcal L_{\mathrm{actor}}
    =
    -
    \frac{
        \mathbb E\!\left[z_C(s,a_\pi,g)\right]
    }{
        \operatorname{sg}\!\left[
            \mathbb E\!\left[|z_C(s,a_\pi,g)|\right]
            + \epsilon
        \right]
    }
    +
    \alpha_{\mathrm{BC}} \mathcal L_{\mathrm{BC}},
\end{equation}

where $\operatorname{sg}[\cdot]$ denotes the stop-gradient operator.

For rejection sampling, the existing flow policy generates multiple candidate actions, and each candidate is evaluated using $C(s,a,g)$. Since only the ranking among candidate actions is required, we do not apply the logit transformation or score normalization.

%% file: text/appendix/algorithm.tex
\section{Algorithm}

We provide pseudocode for IGIS in Algorithm \ref{alg:igis}. IGIS jointly learns the transitive bilinear critic and distilled state-goal representation using intermediate goals sampled from dataset trajectories. Policy extraction can be performed in parallel using the learned IGIS scorer, while intermediate goals are not required at test time.

\begin{algorithm}[t]
\caption{Intermediate-Goal-Informed Scorer (IGIS)}
\label{alg:igis}
\begin{algorithmic}[1]

\Statex \textbf{Representation learning}
\State Initialize state-action representation $\phi(s,a)$,
state-goal representation $\psi(s,g)$,
distilled state-goal representation $\tilde{\psi}(s,g)$,
and policy $\pi(a\mid s,g)$

\While{not converged}
    \State Sample $\tau=(s_0,a_0,s_1,\ldots,s_T)\sim\mathcal{D}$

    \State Sample $i,j\sim\mathrm{Unif}(\{0,1,\ldots,T-1\})$
    such that $i<j$

    \State Sample $k\sim\mathrm{Unif}(\{i,i+1,\ldots,j-1\})$

    \State Set $s=s_i,\; a=a_i,\; w=s_k,\; g=s_j$

    \State Compute the intermediate-goal relevance
    $\rho(s,a,w,g)$ (Equation \ref{method:eq:rho})

    \State Construct the representation target
    $\psi_{\mathrm{tgt}}$ (Equation \ref{method:eq:tgt})

    \State Update $\phi$, $\psi$, and $\tilde{\psi}$ by minimizing the joint objective $L$ (Equation \ref{method:eq:overall_obj})
\EndWhile

\Statex
\Statex \textbf{Policy extraction} \emph{(can be performed in parallel with the above)}

\State Extract $\pi$ using either reparameterized gradients (Equation \ref{prelim:eq:rpg})
or rejection sampling (Equation \ref{prelim:eq:frs}), with the IGIS scorer $C(s,a,g)$ (Equation \ref{method:eq:c}) for action evaluation

\end{algorithmic}
\end{algorithm}

%% file: text/appendix/hyperparameters.tex
\section{Hyperparameters}
\label{appendix:hyperparameters}

% Tables \ref{table:hyperparameters_common} and \ref{table:hyperparameters_task_specific} summarize the common and task-specific hyperparameters for the four challenging long-horizon environments evaluated in Section \ref{experiments:comparison_baselines}. For the additional OGBench tasks evaluated in Section \ref{experiments:additional_ogbench}, we report only the changes to common hyperparameters in Table \ref{table:hyperparameters_standard_common}, along with environment-specific settings in Table \ref{table:hyperparameters_standard_task_specific}.

\textcolor{black}{Tables \ref{table:hyperparameters_common} and \ref{table:hyperparameters_task_specific} summarize the common and task-specific hyperparameters for the four challenging long-horizon environments evaluated in Section \ref{experiments:comparison_baselines}. For the additional OGBench tasks evaluated in Section \ref{experiments:additional_ogbench}, we report only the changes to common hyperparameters in Table \ref{table:hyperparameters_standard_common}, along with environment-specific settings in Table \ref{table:hyperparameters_standard_task_specific}.} The tuple $(p_{\rm cur}, p_{\rm geom}, p_{\rm traj}, p_{\rm rand})$ denotes the hindsight goal relabeling sampling ratios defined in OGBench, corresponding to the proportions of current, geometric, trajectory, and random goals, respectively. We use RPG to denote reparameterized gradients and FRS to denote rejection sampling. For the baseline methods, we follow the hyperparameter settings from TRL.

\input{figures_tables/fig_table_text/hyperparameters}

\input{figures_tables/fig_table_text/hyperparameters_additional}

%% file: figures_tables/fig_table_text/hyperparameters.tex
\begin{table}[t]
  \captionsetup{skip=8pt}
  \caption{\textbf{Common hyperparameters for IGIS.}}
  \label{table:hyperparameters_common}
  \centering

  \setlength{\tabcolsep}{6pt}
  \renewcommand{\arraystretch}{1.1}

  \begin{adjustbox}{max width=\columnwidth}
    \small
    \begin{tabular}{lc}
      \toprule
      \textbf{Hyperparameter} & \textbf{IGIS} \\
      \midrule

      Gradient steps
      & $1 \times 10^{6}$ \\

      Optimizer
      & Adam \\

      Learning rate
      & $3 \times 10^{-4}$ \\

      Batch size
      & 1024 \\

      Target network update rate $\tau$
      & 0.005 \\

      Expectile $\kappa$
      & 0.7 \\

      Actor hidden dimensions
      & $[1024,1024,1024,1024]$ \\

      Critic hidden dimensions
      & $[640,640,640,640]$ \\

      Distilled goal head hidden dimensions
      & $[640,640,640,640]$ \\

      Bilinear representation dimension
      & 512 \\

      Distillation loss coefficient
      & 1.0 \\

      Probability clipping $\epsilon$
      & $10^{-6}$ \\

      \bottomrule
    \end{tabular}
  \end{adjustbox}

  \vspace{-5pt}
\end{table}

%%%%%%%%%%%%%%%%%%%%%%%%%%%%%%%%%%%%%%%%%%%%%%%%%%%%%%%%%%%%%%%%%%%%%%%%%%%%%5

\begin{table*}[t]
  \captionsetup{skip=8pt}
  \caption{\textbf{Task-specific hyperparameters for IGIS.}}
  \label{table:hyperparameters_task_specific}
  \centering

  \setlength{\tabcolsep}{4pt}
  \renewcommand{\arraystretch}{1.1}

  \begin{adjustbox}{max width=\textwidth}
    \small
    \begin{tabular}{lcccc}
      \toprule
      \textbf{Hyperparameter} &
      \textbf{humanoidmaze-giant} &
      \textbf{puzzle-4x5} &
      \textbf{puzzle-4x6} &
      \textbf{cube-quadruple} \\
      \midrule

      Discount $\gamma$
      & 0.999
      & 0.999
      & 0.999
      & 0.99 \\

      % Distance reweighting exponent $\eta$ (\texttt{lam})
      % & 0
      % & 0
      % & 0
      % & 1 \\

      Expectile $\kappa$
      & 0.7
      & 0.7
      & 0.7
      & 0.7 \\

      Action selection / actor update
      & RPG
      & FRS
      & FRS
      & RPG \\

      RPG BC coefficient $\alpha$
      & 0.1
      & --
      & --
      & 10 \\

      FRS candidate count $N$
      & --
      & 32
      & 32
      & -- \\

      FRS flow steps
      & --
      & 10
      & 10
      & -- \\

      IGIS mixing strength $\lambda$
      & 1.0
      & 0.25
      & 0.25
      & 0.5 \\

      Policy goal ratio
      $(p_{\rm cur},p_{\rm geom},p_{\rm traj},p_{\rm rand})$
      & $(0,0,1,0)$
      & $(0,0.5,0,0.5)$
      & $(0,0.5,0,0.5)$
      & $(0,1,0,0)$ \\

      Value goal ratio
      $(p_{\rm cur},p_{\rm geom},p_{\rm traj},p_{\rm rand})$
      & $(0,0,1,0)$
      & $(0,0,1,0)$
      & $(0,0,1,0)$
      & $(0,1,0,0)$ \\

      \bottomrule
    \end{tabular}
  \end{adjustbox}

  \vspace{-5pt}
\end{table*}

%% file: figures_tables/fig_table_text/hyperparameters_additional.tex
\begin{table}[t]
  \captionsetup{skip=8pt}
  \caption{\textcolor{black}{\textbf{Common hyperparameters for IGIS on additional OGBench tasks.}}}
  \label{table:hyperparameters_standard_common}
  \centering

  \setlength{\tabcolsep}{6pt}
  \renewcommand{\arraystretch}{1.1}

  \begin{adjustbox}{max width=\columnwidth}
    \small
    \begin{tabular}{lc}
      \toprule
      \textbf{Hyperparameter} & \textbf{IGIS} \\
      \midrule

      % Gradient steps
      % & $1 \times 10^{6}$ \\

      Actor hidden dimensions
      & $[512,512,512]$ \\

      Value hidden dimensions
      & $[256,256,256]$ \\

      Bilinear representation dimension
      & 256 \\

      % Actor goal ratio
      % $(p_{\rm cur},p_{\rm geom},p_{\rm traj},p_{\rm rand})$
      % & $(0,0,1,0)$ \\

      Value goal ratio
      $(p_{\rm cur},p_{\rm geom},p_{\rm traj},p_{\rm rand})$
      & $(0,1,0,0)$ \\

      % Expectile $\kappa$
      % & 0.7 \\

      \bottomrule
    \end{tabular}
  \end{adjustbox}

  \vspace{-5pt}
\end{table}

%%%%%%%%%%%%%%%%%%%%%%%%%%%%%%%%%%%%%%%%%%%%%%%%%%%%%%%%%%%%%%%%%%%%%%%%%%%%%

\begin{table*}[t]
  \captionsetup{skip=8pt}
  \caption{
    \textcolor{black}{
        \textbf{Task-specific hyperparameters for IGIS on additional OGBench tasks.}
        $\gamma$ denotes the discount factor, $\alpha$ the behavior-cloning coefficient for reparameterized gradients, $\lambda$ the intermediate-goal representation mixing strength, and $N$ the number of candidate actions for flow-based rejection sampling. Policy goal ratios are reported as $(p_{\rm cur},p_{\rm geom},p_{\rm traj},p_{\rm rand})$.
    }
}
  \label{table:hyperparameters_standard_task_specific}
  \centering

  \setlength{\tabcolsep}{4pt}
  \renewcommand{\arraystretch}{1.1}

  \begin{adjustbox}{max width=\textwidth}
    \small
    \begin{tabular}{lccccccc}
      \toprule
      \textbf{Environment} &
      \textbf{$\gamma$} &
      \textbf{$\alpha$} &
      \textbf{$\lambda$} &
      \textbf{$N$} &
      \textbf{FRS flow steps} &
      \textbf{Action selection} &
      \textbf{Policy goal ratio} \\
      \midrule

      scene
      & 0.99
      & 1
      & 0.25
      & --
      & --
      & RPG
      & $(0,1,0,0)$ \\

      cube-single
      & 0.99
      & 1
      & 0.25
      & --
      & --
      & RPG
      & $(0,1,0,0)$ \\

      cube-double
      & 0.99
      & 10
      & 0.25
      & --
      & --
      & RPG
      & $(0,1,0,0)$ \\

      puzzle-3x3
      & 0.99
      & 2
      & 0.25
      & 32
      & 10
      & FRS
      & $(0,0,1,0)$ \\

      puzzle-4x4
      & 0.99
      & 2
      & 0.25
      & 32
      & 10
      & FRS
      & $(0,0,1,0)$ \\

      antmaze-large
      & 0.99
      & 0.7
      & 1.0
      & --
      & --
      & RPG
      & $(0,0,1,0)$ \\

      antsoccer-arena
      & 0.99
      & 0.3
      & 0.25
      & --
      & --
      & RPG
      & $(0,1,0,0)$ \\

      humanoidmaze-medium
      & 0.995
      & 0.1
      & 1.0
      & --
      & --
      & RPG
      & $(0,0,1,0)$ \\

      humanoidmaze-large
      & 0.995
      & 0.1
      & 1.0
      & --
      & --
      & RPG
      & $(0,0,1,0)$ \\

      pointmaze-large
      & 0.99
      & 10
      & 1.0
      & --
      & --
      & RPG
      & $(0,0,1,0)$ \\

      \bottomrule
    \end{tabular}
  \end{adjustbox}

  \vspace{-5pt}
\end{table*}

%% file: text/appendix/additional_experimental_details.tex
\section{Additional Experimental Details}

\subsection{Baselines}
\label{appendix:baselines}

We consider a diverse set of offline GCRL baselines spanning standard flat methods, flat long-horizon value and distance learning approaches, and hierarchical or subgoal-based methods. Below, we briefly summarize the main characteristics of each baseline.

\textbf{GCFQL \citep{park2025flow}:} A flat offline GCRL method that combines a flow-based policy with goal-conditioned Q-learning.

\textbf{GCIQL \citep{kostrikov2021offline}:} A goal-conditioned variant of Implicit Q-Learning that performs value learning together with behavior-regularized action learning.

\textbf{SAC+BC \citep{park2025horizon}:} A standard offline RL method that combines a SAC-based actor-critic with behavior cloning regularization.

\textbf{CRL \citep{eysenbach2022contrastive}:} A flat GCRL method that learns goal-reaching representations and value structure through a contrastive objective.

\textbf{QRL \citep{wang2023optimal}:} A long-horizon GCRL method that learns goal-reaching distances using a quasimetric structure and exploits the triangle inequality.

\textbf{SAW \citep{zhou2025flattening}:} A method that transfers information from subgoal-conditioned policies into a single flat final-goal policy through advantage-weighted bootstrapping.

\textbf{HIQL \citep{park2023hiql}:} A hierarchical offline GCRL method in which a high-level policy generates intermediate subgoals and a low-level policy reaches them using primitive actions.

\textbf{TRL \citep{park2026transitive}:} A method that performs long-horizon value learning in a divide-and-conquer manner using transitive relations through intermediate states.

\subsection{\textcolor{black}{Additional OGBench Environments}}
\label{appendix:additional_env_info}
\textcolor{black}{We additionally evaluate IGIS on 10 OGBench environments spanning diverse goal-reaching tasks, including robotic navigation, ball control, object manipulation, and puzzle solving. Unlike the 100M-transition datasets used in our challenging long-horizon experiments, these evaluations use standard-size OGBench datasets.}

\textcolor{black}{The navigation environments include \texttt{pointmaze-large}, \texttt{antmaze-large}, \texttt{humanoidmaze-medium}, and \texttt{humanoidmaze-large}. In \texttt{pointmaze-large}, a point agent navigates a two-dimensional maze to reach a target location, while \texttt{antmaze-large} requires a quadrupedal robot to navigate through a maze. The \texttt{humanoidmaze-medium} and \texttt{humanoidmaze-large} environments follow the same humanoid navigation setting as \texttt{humanoidmaze-giant} in the main experiments, but differ in maze size.}

\textcolor{black}{The \texttt{antsoccer-arena} environment requires an ant robot to control a ball and move it to a target location. The manipulation environments include \texttt{cube-single}, \texttt{cube-double}, and \texttt{scene}. The \texttt{cube-single} and \texttt{cube-double} environments follow the same manipulation setting as \texttt{cube-quadruple} in the main experiments, but involve manipulating one and two cubes, respectively. In \texttt{scene}, a robotic arm manipulates multiple objects to reach a target configuration.}

\textcolor{black}{Finally, \texttt{puzzle-3x3} and \texttt{puzzle-4x4} follow the same Lights Out–style puzzle-solving setting as \texttt{puzzle-4x5} and \texttt{puzzle-4x6} in the main experiments, but differ in the size of the button grid.}

\subsection{Oracle Representation}
\label{appendix:oracle_repr}

In the oracle-representation setting, QRL, TRL, and IGIS require an additional distillation step because their long-horizon learning mechanisms rely on states and goals being represented in the same space. In particular, QRL and TRL exploit quasimetric or transitive goal-reaching structure under a formulation in which states and goals share the same space. Directly replacing the full goal state $g\in\mathcal S$ with its oracle representation $\varphi(g)\in\mathcal Z$ would therefore break this same-space structure.

Following the setup of TRL, we first train the long-horizon critic using full goal observations and then distill the learned information into a separate module conditioned on the oracle goal representation. For TRL, the scalar critic $Q(s,a,g)$ is distilled into an oracle-conditioned critic $Q_\varphi(s,a,\varphi(g))$, from which the policy is subsequently learned. IGIS follows the same experimental principle, but differs in what is distilled. We use the full-observation transitive bilinear critic as the teacher and distill intermediate-goal-informed state-goal information into the oracle-goal-conditioned action-scoring representation $\tilde{\psi}(s,\varphi(g))$.

%% file: text/appendix/additional_experiments.tex
\section{Additional Experiments}

\subsection{\textcolor{black}{Additional OGBench Evaluation Results}}

\label{appendix:additional_ogbench_results}

\textcolor{black}{Table \ref{table:standard_full_results} presents the full evaluation results across 50 tasks from 10 OGBench environments. We report the success rates for individual tasks and the overall success rate for each environment.}

\input{figures_tables/fig_table_text/table_additional_env_all}

\subsection{\textcolor{black}{Action-Score Dispersion Analysis}}
\label{appendix:action_dispersion}

\input{figures_tables/fig_table_text/fig_action_dispersion}

\textcolor{black}{To examine whether IGIS provides a scoring signal that distinguishes primitive actions even for distant goals, we conduct an action-score dispersion analysis on \texttt{humanoidmaze-giant}. We compare three independently trained scorers: IGIS with $\lambda=1$, IGIS with $\lambda=0$, which removes intermediate-goal representation mixing, and TRL. For evaluation, we additionally use two policies: the RPG actor of IGIS with $\lambda=1$ to generate evaluation trajectories and a separately trained goal-conditioned flow policy to sample candidate actions. We evaluate 15 episodes per task and sample 32 candidate actions every 100 environment steps along successful trajectories. All three scorers evaluate the same state-goal pairs and candidate actions. To compare scores on a common $(0,1)$ scale, we use the probability-valued scores of IGIS and apply the sigmoid function to the logit scores of TRL's critic.}

\textcolor{black}{For each state-goal pair $(s,g)$, we define the action-score dispersion of method $m$ as the average absolute score difference across all pairs of candidate actions:}

\begin{equation}
    \mathrm{Disp}_m(s,g) = \frac{2}{K(K-1)} \sum_{1\leq i<j\leq K} \left| S_m(s,a_i,g)-S_m(s,a_j,g) \right|,
\end{equation}

\textcolor{black}{where $K$ is the number of candidate actions and $S_m$ denotes the probability-scale action score of method $m$. Higher dispersion indicates greater separation among the scores assigned to candidate actions. As a proxy for goal distance, we use the number of environment steps remaining until goal completion along successful rollouts (Remaining Steps to Success). Measurements are grouped into 100-step bins, first averaged within each episode, and then aggregated across successful episodes contributing to each bin to compute the mean and standard deviation.}

\textcolor{black}{Figure \ref{fig:action_dispersion} presents action-score dispersion across five evaluation tasks in \texttt{humanoidmaze-giant}. IGIS with $\lambda=1$ maintains greater action-score separation for distant goals. In contrast, IGIS with $\lambda=0$ and TRL show limited score separation for distant goals, with larger differences emerging only as the agent approaches the goal. Interestingly, the differences in score dispersion among the three methods are relatively small on Task 5 (Figure \ref{fig:action_dispersion_task5}), where TRL already achieves a high success rate, as shown in Table \ref{table:baseline_all}. Taken together, these observations indicate that IGIS provides more discriminative action scores for distant goals and suggest that improved score separation may contribute to stronger goal-reaching performance.}

\subsection{\textcolor{black}{Additional Ablations on Intermediate-Goal Distillation}}

\input{figures_tables/fig_table_text/table_additional_rho_ablations}

\textcolor{black}{\textbf{Representation vs. Scalar-Score Distillation.} To evaluate the effectiveness of distilling intermediate-goal information at the representation level, we compare IGIS with a scalar-score distillation variant. The scalar-score variant uses the same intermediate-goal information as IGIS but distills a mixture of final-goal and intermediate-goal scalar action scores instead of the state-goal representation. As shown in Table \ref{table:ablation_scalar_distillation}, IGIS outperforms the scalar-score distillation variant on both \texttt{humanoidmaze-giant} and \texttt{puzzle-4x6}. These results demonstrate that distilling intermediate-goal information into the state-goal representation yields better goal-reaching performance than distilling scalar action scores in the evaluated environments.}

\textcolor{black}{\textbf{Relevance Weighting.} We further examine the role of the critic-based relevance score $\rho$ by introducing a constant-relevance variant that fixes $\rho=1$, applying intermediate-goal representation mixing regardless of intermediate-goal relevance. As reported in Table \ref{table:ablation_relevance}, IGIS consistently outperforms this variant in both environments. This comparison highlights the benefit of adaptively weighting intermediate-goal representations according to their relevance, rather than treating all intermediate goals equally.}

%% file: figures_tables/fig_table_text/table_additional_env_all.tex
\begin{table*}[t]
  \captionsetup{skip=6pt}
  \caption{\textcolor{black}{\textbf{Additional OGBench evaluation results.}
  Success rates across 50 evaluation tasks from 10 OGBench environments. Bold values indicate performance values within a 5-point range of the maximum in each row. Standard deviations across 4 random seeds are shown.}}
  \label{table:standard_full_results}
  \centering

  \setlength{\tabcolsep}{1.8pt}
  \renewcommand{\arraystretch}{0.95}

  \newcommand{\res}[2]{%
    \makebox[2.0em][r]{#1}%
    {\scriptsize$\pm$}%
    \makebox[2.0em][l]{\scriptsize #2}%
  }
  \newcommand{\bres}[2]{%
    \makebox[2.0em][r]{\textbf{#1}}%
    {\scriptsize$\pm$}%
    \makebox[2.0em][l]{\scriptsize #2}%
  }

  \begin{adjustbox}{max totalsize={\textwidth}{0.88\textheight},center}
    \scriptsize
    \begin{tabular}{llccccccccc}
      \toprule
      \textbf{Environment} &
      \textbf{Task} &
      \textbf{GCFQL} &
      \textbf{GCIQL} &
      \textbf{SAC+BC} &
      \textbf{CRL} &
      \textbf{QRL} &
      \textbf{SAW} &
      \textbf{HIQL} &
      \textbf{TRL} &
      \textbf{IGIS} \\
      \midrule

      \multirow{6}{*}{\shortstack[l]{pointmaze-large\\-navigate-oraclerep-v0}}
      & task1   & \bres{99}{1} & \res{92}{9}  & \res{53}{24} & \res{23}{18} & \res{31}{28} & \bres{100}{0} & \bres{96}{3}  & \res{52}{19} & \res{65}{23} \\
      & task2   & \bres{37}{20}  & \res{0}{0}   & \res{3}{4}   & \bres{42}{28} & \res{5}{6}   & \res{23}{22}  & \res{36}{33}  & \res{1}{2}   & \res{0}{0}   \\
      & task3   & \res{84}{11}  & \res{76}{13} & \res{17}{9}  & \res{67}{14} & \res{0}{0}   & \bres{100}{0} & \res{82}{6}   & \res{7}{5}   & \res{16}{15} \\
      & task4   & \res{81}{6}   & \res{0}{0}   & \res{23}{10} & \res{13}{18} & \res{1}{2}   & \bres{100}{0} & \res{78}{20}  & \res{41}{13} & \res{48}{37} \\
      & task5   & \bres{94}{7}  & \res{0}{0}   & \res{30}{22} & \res{21}{8}  & \res{0}{0}   & \bres{99}{1}  & \bres{97}{4}  & \res{64}{14} & \res{70}{16} \\
      \cmidrule(lr){2-11}
      & overall & \res{79}{5}  & \res{34}{3}  & \res{25}{3}  & \res{33}{7}  & \res{7}{7}   & \bres{85}{5}  & \res{78}{9}   & \res{33}{5}  & \res{40}{10} \\
      \midrule

      \multirow{6}{*}{\shortstack[l]{antmaze-large-navigate\\-oraclerep-v0}}
      & task1   & \res{34}{21}  & \res{23}{13} & \res{3}{3}   & \bres{87}{9} & \res{51}{15} & \res{82}{13}  & \bres{89}{4}  & \res{57}{13} & \res{67}{21} \\
      & task2   & \res{13}{10}  & \res{44}{20} & \res{22}{12} & \res{64}{25} & \res{69}{12} & \res{36}{23}  & \bres{82}{2}  & \res{66}{4}  & \bres{83}{8} \\
      & task3   & \res{68}{13} & \res{82}{6}  & \res{53}{10} & \res{91}{3} & \bres{96}{3} & \bres{95}{2}  & \bres{99}{1}  & \res{80}{4}  & \res{90}{4} \\
      & task4   & \res{4}{6}    & \res{15}{7}  & \res{17}{9}  & \bres{92}{4} & \res{57}{16} & \res{46}{11}  & \bres{94}{3}  & \res{8}{8}   & \res{34}{8} \\
      & task5   & \res{9}{9}    & \res{20}{7}  & \res{17}{5}  & \bres{90}{6} & \res{61}{12} & \res{62}{12}  & \bres{89}{7}  & \res{18}{11} & \res{42}{10} \\
      \cmidrule(lr){2-11}
      & overall & \res{26}{7}   & \res{37}{8}  & \res{22}{4}  & \res{85}{7}  & \res{67}{8}  & \res{64}{5}   & \bres{91}{2}  & \res{46}{5}  & \res{63}{4} \\
      \midrule

      \multirow{6}{*}{\shortstack[l]{humanoidmaze-medium-navigate\\-oraclerep-v0}}
      & task1   & \res{21}{8}   & \res{31}{9}  & \res{10}{7}  & \res{91}{8}  & \res{8}{12}  & \res{84}{7}   & \res{81}{6}   & \res{76}{6}  & \bres{97}{2} \\
      & task2   & \res{43}{7}   & \res{82}{9}  & \res{6}{4}   & \bres{96}{1} & \res{22}{29} & \res{91}{2}   & \res{90}{5}   & \bres{96}{2} & \bres{97}{3} \\
      & task3   & \res{36}{4}   & \res{6}{6}   & \res{8}{5}   & \bres{72}{17} & \res{30}{21} & \res{65}{16}  & \bres{72}{5}  & \res{8}{8}   & \res{22}{10} \\
      & task4   & \res{11}{6}   & \res{0}{0}   & \res{2}{1}   & \res{8}{7}   & \res{9}{9}   & \res{34}{10}  & \bres{61}{6}  & \res{11}{3}  & \res{3}{4} \\
      & task5   & \res{34}{9}   & \res{63}{12} & \res{11}{5}  & \bres{93}{4} & \res{20}{19} & \bres{94}{4}  & \res{87}{4}   & \res{92}{3}  & \bres{98}{3} \\
      \cmidrule(lr){2-11}
      & overall & \res{29}{3}   & \res{36}{3}  & \res{7}{2}   & \res{72}{5}  & \res{18}{17} & \bres{74}{5}  & \bres{78}{4}  & \res{57}{1}  & \res{63}{3} \\
      \midrule

      \multirow{6}{*}{\shortstack[l]{humanoidmaze-large-navigate\\-oraclerep-v0}}
      & task1   & \res{3}{3}    & \res{10}{1}  & \res{1}{1}   & \bres{49}{17} & \res{3}{3}   & \res{29}{10}  & \res{31}{16}  & \res{9}{6}   & \res{34}{14} \\
      & task2   & \res{0}{0}    & \res{0}{0}   & \res{0}{0}   & \res{1}{1}   & \res{0}{0}   & \res{1}{1}    & \bres{9}{6}   & \res{0}{0}   & \res{0}{0} \\
      & task3   & \res{10}{1}   & \res{11}{6}  & \res{3}{1}   & \res{63}{25} & \res{9}{6}   & \bres{80}{6}  & \bres{75}{7}  & \res{29}{9}  & \res{53}{26} \\
      & task4   & \res{1}{1}    & \res{2}{1}   & \res{3}{3}   & \res{9}{8}   & \res{0}{0}   & \res{25}{2}   & \bres{39}{3}  & \res{4}{4}   & \res{0}{0} \\
      & task5   & \res{3}{3}    & \res{0}{0}   & \res{2}{2}   & \bres{20}{17} & \res{1}{1}   & \bres{24}{9}  & \bres{21}{6}  & \res{0}{0}   & \res{0}{0} \\
      \cmidrule(lr){2-11}
      & overall & \res{4}{1}    & \res{5}{1}   & \res{2}{1}   & \res{28}{5}  & \res{3}{2}   & \bres{32}{3}  & \bres{35}{5}  & \res{8}{1}   & \res{18}{4} \\
      \midrule

      \multirow{6}{*}{\shortstack[l]{antsoccer-arena-navigate\\-oraclerep-v0}}
      & task1   & \res{29}{4}   & \res{86}{6}  & \res{7}{4}   & \res{52}{11}  & \res{20}{5}  & \res{26}{8}   & \res{47}{6}   & \bres{89}{3} & \bres{93}{0} \\
      & task2   & \res{29}{6}   & \bres{92}{4} & \res{6}{3}   & \res{36}{4}  & \res{21}{3}  & \res{28}{3}   & \res{50}{8}   & \res{85}{5}  & \bres{90}{4} \\
      & task3   & \res{18}{7}   & \bres{87}{5} & \res{2}{3}   & \res{49}{10} & \res{13}{6}  & \res{31}{5}   & \res{59}{12}  & \bres{89}{5} & \bres{88}{8} \\
      & task4   & \res{14}{6}   & \bres{59}{2} & \res{2}{1}   & \res{13}{7}  & \res{3}{3}   & \res{19}{5}   & \res{18}{4}   & \res{48}{12} & \bres{55}{14} \\
      & task5   & \res{17}{10}  & \res{63}{7}  & \res{1}{1}   & \res{22}{8}  & \res{8}{3}   & \res{25}{7}   & \res{24}{10}  & \res{53}{3}  & \bres{81}{11} \\
      \cmidrule(lr){2-11}
      & overall & \res{22}{4}   & \bres{77}{3} & \res{3}{1}   & \res{35}{5}  & \res{13}{1}  & \res{26}{3}   & \res{39}{6}   & \res{73}{4}  & \bres{81}{4} \\
      \midrule

      \multirow{6}{*}{\shortstack[l]{cube-single-play\\-oraclerep-v0}}
      & task1   & \bres{96}{3}  & \bres{97}{3} & \res{7}{9}  & \res{64}{6}  & \res{6}{7}   & \res{83}{3}   & \res{81}{9}   & \bres{98}{2} & \bres{96}{4} \\
      & task2   & \bres{99}{1}  & \bres{96}{3} & \res{8}{6}   & \res{61}{8}  & \res{8}{4}   & \res{89}{5}   & \res{76}{6}   & \bres{97}{3} & \bres{98}{3} \\
      & task3   & \bres{99}{1}  & \bres{99}{1} & \res{9}{6}   & \res{69}{9}  & \res{9}{3}   & \res{89}{8}   & \res{82}{9}   & \bres{99}{1} & \bres{98}{3} \\
      & task4   & \bres{99}{1}  & \res{92}{4}  & \res{6}{2}   & \res{56}{10} & \res{2}{2}   & \res{72}{5}   & \res{77}{6}   & \res{93}{6}  & \res{91}{10} \\
      & task5   & \bres{94}{4}  & \bres{89}{5} & \res{5}{5}   & \res{66}{18} & \res{3}{2}   & \res{71}{5}   & \res{67}{3}   & \res{87}{7}  & \res{88}{4} \\
      \cmidrule(lr){2-11}
      & overall & \bres{97}{1}  & \bres{95}{1} & \res{7}{2}   & \res{63}{5}  & \res{6}{3}   & \res{81}{2}   & \res{76}{3}   & \bres{95}{2} & \bres{94}{2} \\
      \midrule

      \multirow{6}{*}{\shortstack[l]{cube-double-play\\-oraclerep-v0}}
      & task1   & \bres{91}{7}  & \bres{92}{6} & \res{6}{5}   & \res{77}{8}  & \res{7}{4}   & \res{36}{4}   & \res{82}{7}   & \res{73}{5}  & \res{79}{6} \\
      & task2   & \bres{89}{4}  & \bres{84}{7} & \res{0}{0}   & \res{42}{9}  & \res{0}{0}   & \res{3}{2}    & \res{21}{6}   & \res{23}{7}  & \res{52}{3} \\
      & task3   & \bres{91}{4}  & \res{85}{2}  & \res{0}{0}   & \res{39}{10} & \res{0}{0}   & \res{1}{1}    & \res{26}{11}  & \res{30}{11} & \res{54}{8} \\
      & task4   & \bres{9}{4}   & \bres{12}{9} & \res{0}{0}   & \res{1}{1}   & \res{0}{0}   & \res{1}{1}    & \bres{10}{1}  & \res{3}{3}   & \res{3}{1} \\
      & task5   & \bres{76}{9}  & \res{45}{8}  & \res{0}{0}   & \res{17}{4}  & \res{0}{0}   & \res{3}{4}    & \res{16}{5}   & \res{18}{7}  & \res{31}{7} \\
      \cmidrule(lr){2-11}
      & overall & \bres{71}{3}  & \res{64}{4}  & \res{1}{1}   & \res{35}{3}  & \res{1}{1}   & \res{9}{2}    & \res{31}{4}   & \res{30}{5}  & \res{44}{4} \\
      \midrule

      \multirow{6}{*}{\shortstack[l]{scene-play\\-oraclerep-v0}}
      & task1   & \bres{98}{1}  & \bres{99}{1} & \res{14}{8}  & \res{71}{13} & \res{19}{8}  & \res{75}{8}   & \res{88}{5}   & \bres{97}{2} & \bres{94}{3} \\
      & task2   & \res{69}{11}  & \bres{96}{2} & \res{2}{1}   & \res{14}{4}  & \res{2}{2}   & \res{39}{7}   & \res{59}{7}   & \bres{95}{3} & \bres{93}{7} \\
      & task3   & \res{86}{9}   & \res{89}{8}  & \res{2}{3}   & \res{33}{9}  & \res{1}{1}   & \res{24}{9}   & \res{44}{8}   & \bres{97}{3} & \res{79}{5} \\
      & task4   & \bres{87}{14} & \res{13}{11} & \res{3}{1}   & \res{12}{3}  & \res{6}{3}   & \res{37}{17}  & \res{54}{7}   & \res{76}{17} & \res{78}{6} \\
      & task5   & \bres{45}{8}  & \res{10}{9}  & \res{0}{0}   & \res{2}{2}   & \res{1}{1}   & \res{22}{9}   & \res{20}{8}   & \res{18}{9}  & \res{15}{14} \\
      \cmidrule(lr){2-11}
      & overall & \bres{77}{6}  & \res{61}{3}  & \res{4}{2}   & \res{26}{5}  & \res{6}{2}   & \res{39}{5}   & \res{53}{9}   & \bres{77}{2} & \bres{72}{3} \\
      \midrule

      \multirow{6}{*}{\shortstack[l]{puzzle-3x3-play\\-oraclerep-v0}}
      & task1   & \bres{99}{1}  & \bres{99}{1} & \res{4}{4}  & \res{15}{8}  & \res{3}{3}   & \res{8}{6}    & \res{13}{4}   & \bres{99}{1} & \bres{99}{1} \\
      & task2   & \res{78}{35}  & \bres{99}{1} & \res{1}{2}   & \res{6}{3}   & \res{0}{0}   & \res{2}{2}    & \res{5}{4}    & \bres{99}{1} & \bres{100}{0} \\
      & task3   & \res{58}{46}  & \bres{99}{1} & \res{1}{1}   & \res{1}{1}   & \res{0}{0}   & \res{0}{0}    & \res{2}{3}    & \bres{100}{0} & \bres{99}{1} \\
      & task4   & \res{53}{48}  & \bres{98}{2} & \res{0}{0}   & \res{1}{1}   & \res{0}{0}   & \res{1}{1}    & \res{3}{3}    & \bres{98}{1} & \bres{100}{0} \\
      & task5   & \res{61}{37}  & \bres{95}{2} & \res{1}{1}   & \res{2}{2}   & \res{0}{0}   & \res{1}{1}    & \res{1}{1}    & \bres{99}{1} & \bres{100}{0} \\
      \cmidrule(lr){2-11}
      & overall & \res{70}{31}  & \bres{98}{0} & \res{1}{1}   & \res{5}{1}   & \res{1}{1}   & \res{2}{2}    & \res{5}{1}    & \bres{99}{0} & \bres{100}{0} \\
      \midrule

      \multirow{6}{*}{\shortstack[l]{puzzle-4x4-play\\-oraclerep-v0}}
      & task1   & \bres{83}{11} & \res{33}{14} & \res{1}{1}   & \res{1}{1}   & \res{0}{0}   & \res{1}{1}    & \res{0}{0}    & \res{47}{5}  & \res{57}{9} \\
      & task2   & \bres{64}{31} & \res{0}{0}   & \res{0}{0}   & \res{0}{0}   & \res{0}{0}   & \res{1}{1}    & \res{0}{0}    & \res{17}{5}  & \res{46}{19} \\
      & task3   & \bres{71}{16} & \res{58}{10} & \res{0}{0}   & \res{1}{1}   & \res{0}{0}   & \res{0}{0}    & \res{0}{0}    & \res{38}{13} & \res{59}{1} \\
      & task4   & \bres{66}{21} & \res{22}{5}  & \res{1}{1}   & \res{1}{1}   & \res{0}{0}   & \res{1}{1}    & \res{0}{0}    & \res{34}{2}  & \res{41}{14} \\
      & task5   & \bres{65}{14} & \res{29}{9}  & \res{0}{0}   & \res{0}{0}   & \res{0}{0}   & \res{0}{0}    & \res{0}{0}    & \res{32}{6}  & \res{44}{9} \\
      \cmidrule(lr){2-11}
      & overall & \bres{70}{16} & \res{28}{4}  & \res{0}{0}   & \res{0}{0}   & \res{0}{0}   & \res{0}{0}    & \res{0}{0}    & \res{34}{4}  & \res{49}{10} \\
      \bottomrule
    \end{tabular}
  \end{adjustbox}
  \vspace{-6pt}
\end{table*}

%% file: figures_tables/fig_table_text/fig_action_dispersion.tex
\begin{figure*}[t]
    \centering

    % Row 1: Task 1, Task 2
    \begin{subfigure}{0.48\textwidth}
        \centering
        \includegraphics[width=\linewidth,keepaspectratio]
        {figures_tables/data/action_dispersion/task1_modified.pdf}
        \caption{Task 1}
        \label{fig:action_dispersion_task1}
    \end{subfigure}
    \hfill
    \begin{subfigure}{0.48\textwidth}
        \centering
        \includegraphics[width=\linewidth,keepaspectratio]
        {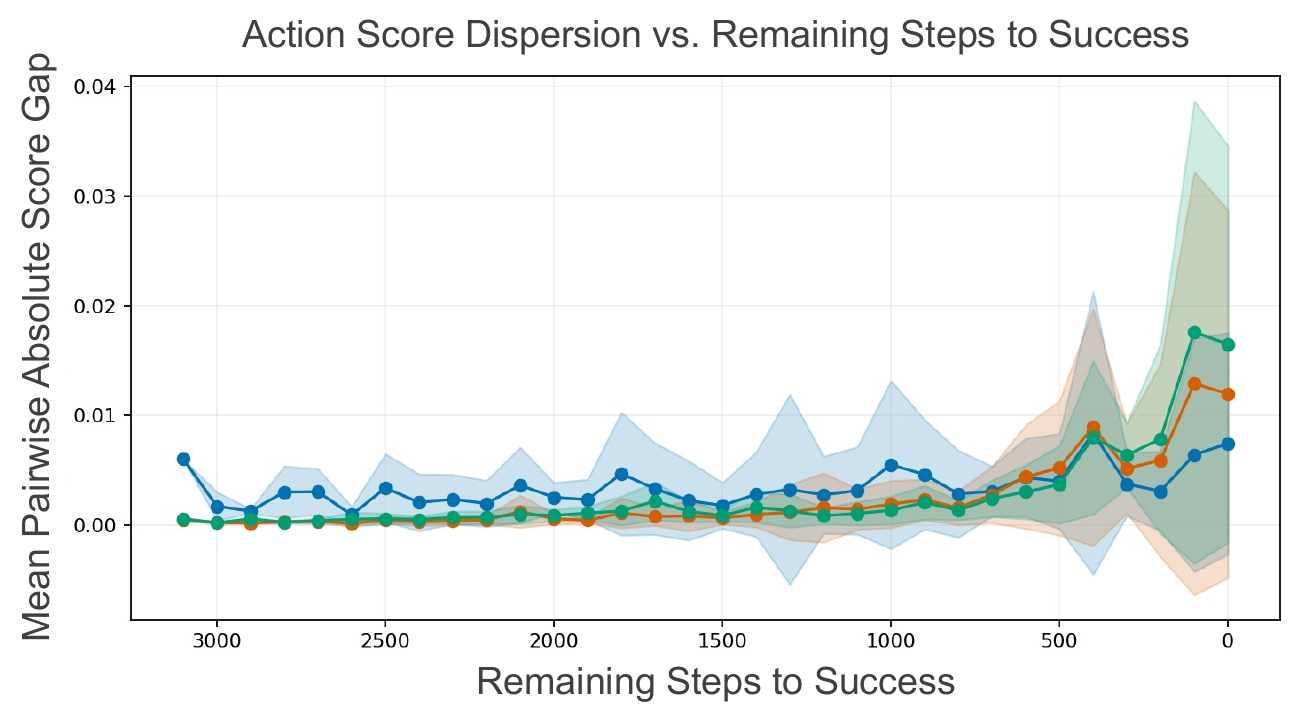}
        \caption{Task 2}
        \label{fig:action_dispersion_task2}
    \end{subfigure}

    \vspace{4pt}

    % Row 2: Task 3, Task 4
    \begin{subfigure}{0.48\textwidth}
        \centering
        \includegraphics[width=\linewidth,keepaspectratio]
        {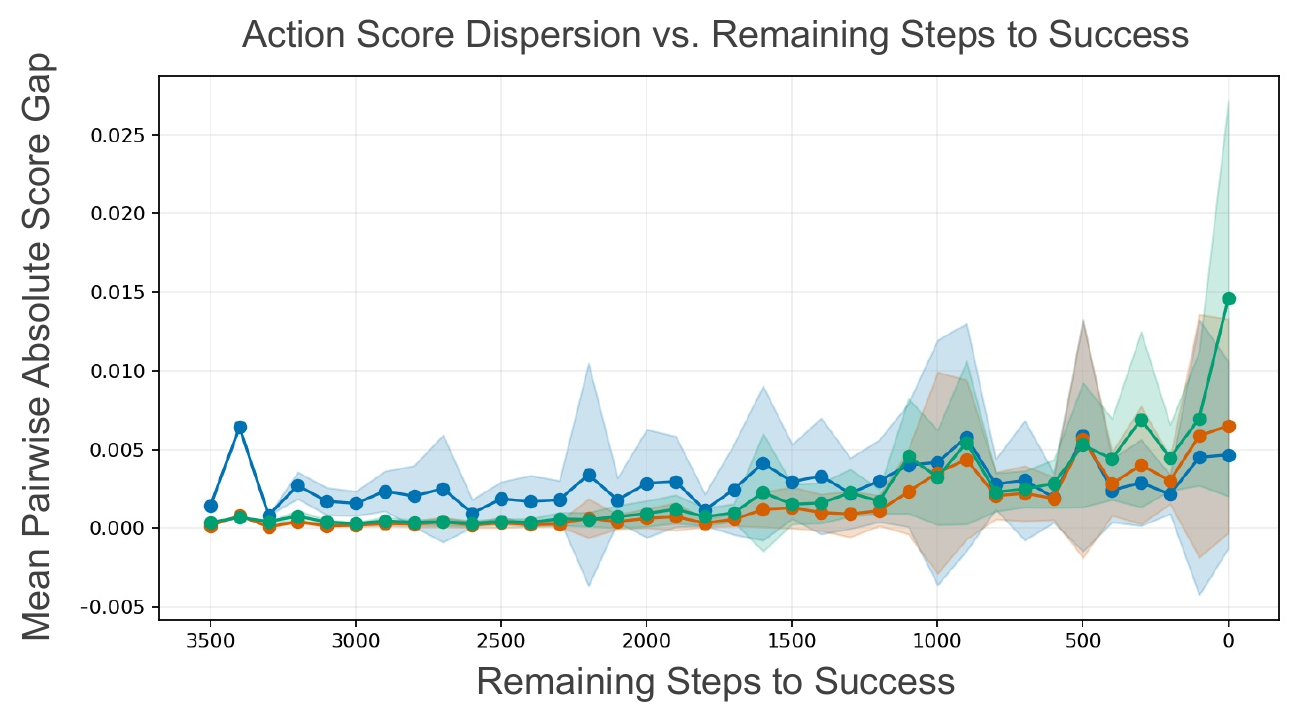}
        \caption{Task 3}
        \label{fig:action_dispersion_task3}
    \end{subfigure}
    \hfill
    \begin{subfigure}{0.48\textwidth}
        \centering
        \includegraphics[width=\linewidth,keepaspectratio]
        {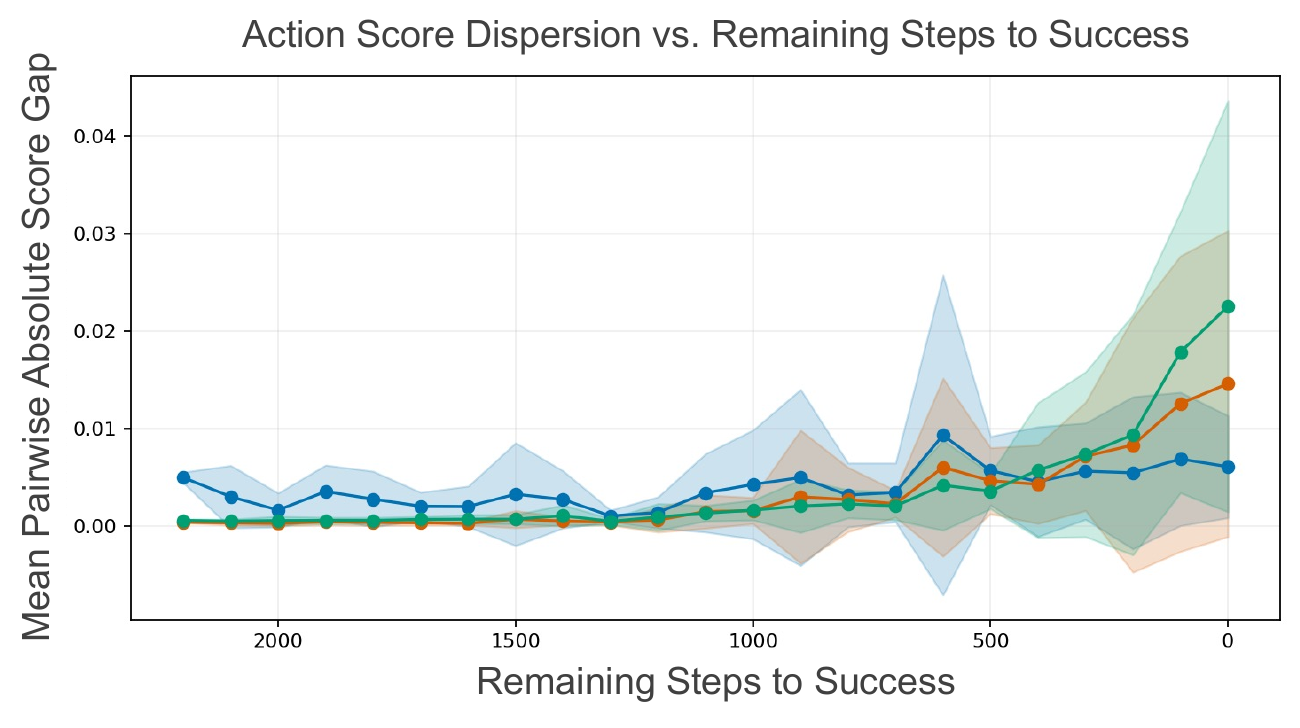}
        \caption{Task 4}
        \label{fig:action_dispersion_task4}
    \end{subfigure}

    \vspace{4pt}

    % Row 3: Task 5 (centered)
    \begin{subfigure}{0.48\textwidth}
        \centering
        \includegraphics[width=\linewidth,keepaspectratio]
        {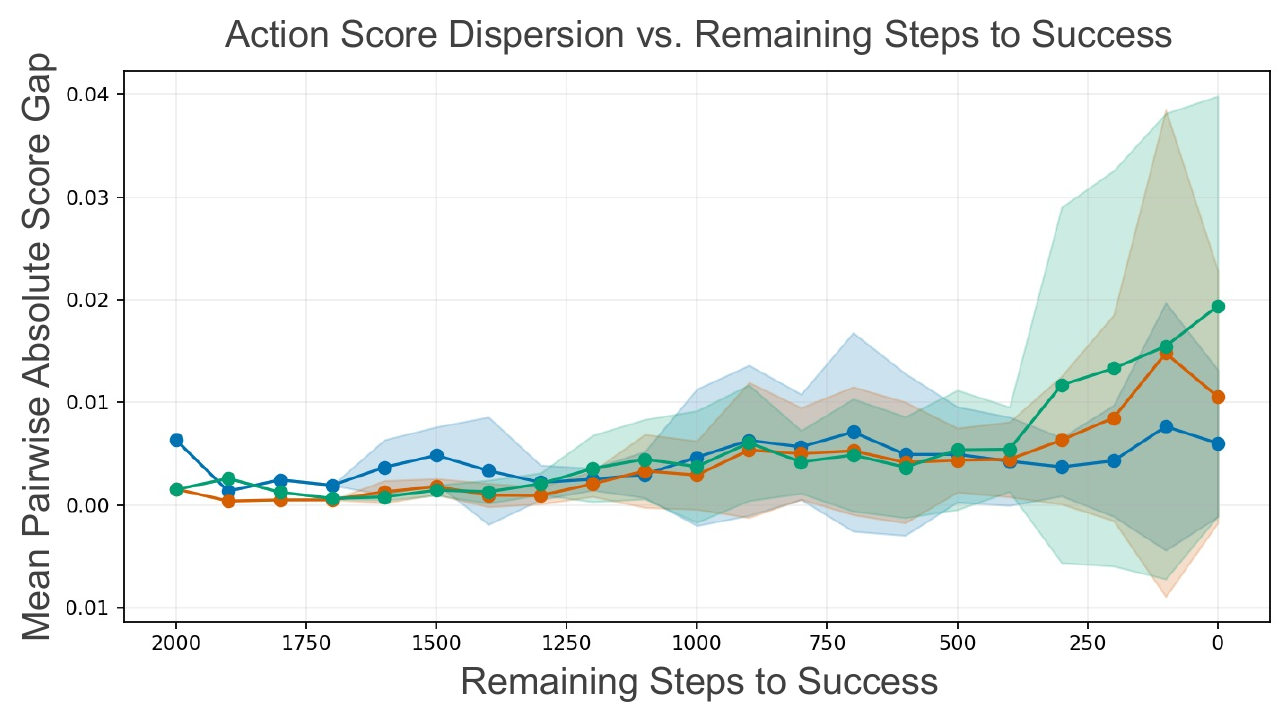}
        \caption{Task 5}
        \label{fig:action_dispersion_task5}
    \end{subfigure}

    \caption{
        \textcolor{black}{\textbf{Action-score dispersion across goal distances on \texttt{humanoidmaze-giant}.}
        Each panel shows mean pairwise score differences for IGIS ($\lambda=1$), IGIS ($\lambda=0$), and TRL on one of five evaluation tasks. The x-axis indicates remaining steps to success, and shaded regions represent standard deviations across successful episodes.}
    }
    \label{fig:action_dispersion}
\end{figure*}

%% file: figures_tables/fig_table_text/table_additional_rho_ablations.tex
\begin{table}[t]
  \captionsetup{skip=8pt}
  \caption{\textbf{Representation vs. Scalar-Score Distillation.}}
  \label{table:ablation_scalar_distillation}
  \centering

  \setlength{\tabcolsep}{6pt}
  \renewcommand{\arraystretch}{1.05}

  \begin{adjustbox}{max width=\columnwidth}
    \small
    \begin{tabular}{lcc}
      \toprule
      \textbf{Environment} &
      \textbf{Scalar-score distillation} &
      \textbf{IGIS} \\
      \midrule

      humanoidmaze-giant &
      75 {\scriptsize$\pm$ 11} &
      \textbf{96} {\scriptsize$\pm$ 1} \\

      puzzle-4x6 &
      63 {\scriptsize$\pm$ 6} &
      \textbf{71} {\scriptsize$\pm$ 3} \\

      \bottomrule
    \end{tabular}
  \end{adjustbox}

  \vspace{-5pt}
\end{table}

\begin{table}[t]
  \captionsetup{skip=8pt}
  \caption{\textbf{Relevance Weighting Ablation.}}
  \label{table:ablation_relevance}
  \centering

  \setlength{\tabcolsep}{6pt}
  \renewcommand{\arraystretch}{1.05}

  \begin{adjustbox}{max width=\columnwidth}
    \small
    \begin{tabular}{lcc}
      \toprule
      \textbf{Environment} &
      \textbf{Constant relevance ($\rho=1$)} &
      \textbf{IGIS} \\
      \midrule

      humanoidmaze-giant &
      92 {\scriptsize$\pm$ 2} &
      \textbf{96} {\scriptsize$\pm$ 1} \\

      puzzle-4x6 &
      60 {\scriptsize$\pm$ 9} &
      \textbf{71} {\scriptsize$\pm$ 3} \\

      \bottomrule
    \end{tabular}
  \end{adjustbox}

  \vspace{-5pt}
\end{table}

%% file: text/appendix/limitations.tex
\section{Limitations}

IGIS improves primitive-action discrimination for distant final goals by leveraging intermediate-goal information, but there are two important considerations regarding its current design. First, the appropriate degree of intermediate-goal supervision can vary across tasks. In some environments, shorter-horizon information that is more directly related to the current action may play a more important role, whereas in others, preserving the final-goal relation more strongly may be preferable. Accordingly, the relative contributions of $\psi(s,g)$ and $\psi(s,w)$ required for effective action scoring can differ across tasks. IGIS accounts for this variation by controlling the balance between the final-goal and intermediate-goal representations through the relevance score $\rho$ and the mixing coefficient $\lambda$. A promising direction for future work is to develop an adaptive mechanism that automatically determines this mixing ratio based on the characteristics of each task.

Second, the quality of the training signal in IGIS depends on the quality of the offline dataset. Since intermediate goals are sampled from dataset trajectories, the usefulness of the resulting supervision is influenced by whether the dataset contains trajectories that provide informative intermediate states between the current state and the final goal. Poor coverage or low-quality trajectories may limit the availability of such intermediate-goal information and can also affect the accuracy of the learned transitive critic used to compute $\rho(s,a,w,g)$. Thus, the effectiveness of IGIS depends in part on whether the offline dataset provides sufficiently informative trajectory structure for intermediate-goal supervision.